\pdfoutput=1
\documentclass[10pt,twocolumn,letterpaper]{article}
\usepackage[pagenumbers]{cvpr}

\usepackage{colortbl}
\definecolor{grpbg}{gray}{0.9}
\definecolor{ovbg}{RGB}{253,231,208}

\definecolor{cvprblue}{rgb}{0.21,0.49,0.74}
\usepackage[pagebackref,breaklinks,colorlinks,allcolors=cvprblue]{hyperref}
\def\confName{CVPR}
\def\confYear{2027}
\newcommand{\bench}{LedgerSVG\xspace}

\title{LedgerSVG: Requirement-Ledger Evaluation for\\Broad-Coverage SVG Generation and Stateful Editing}
\author{
Minrui Huang$^{1}$ \quad Miuyi Chan$^{2}$ \quad Jiaxin Li$^{2}$ \quad Zhimeng Zhang$^{1}$ \quad Haiyang Sun$^{1}$\\
Wenyou Yi$^{1}$ \quad Hao Chen$^{1}$ \quad Zhou Zhao$^{1,\dagger}$\\
{\small $^{1}$Zhejiang University \quad $^{2}$Jinan University \quad $^{\dagger}$Corresponding author}\\[2pt]
{\small\texttt{\{huangminrui, zhimeng, sunsealucky, haochen21, zhaozhou\}@zju.edu.cn}}\\
{\small\texttt{chanmia1612@gmail.com, lijiaxin2025@stu2025.jnu.edu.cn, yiwenyou\char95allen@outlook.com}}
}

\begin{document}
\maketitle
\begin{abstract}
Multimodal large language models can generate Scalable Vector Graphics (SVG) from text or images and edit existing designs.
In real design work, however, each new instruction must be applied without breaking the existing design or the requests made before it.
Current SVG benchmarks focus on icons and single-turn tasks, and their similarity metrics and holistic scores can obscure unmet requirements.
It therefore remains unclear whether models can satisfy new requests while preserving earlier ones.
To fill this gap, we present \bench, a benchmark of 168 source designs from six families and 600 test tasks with 2,840 atomic goals over five task cells, including sequential editing on the model's own outputs.
Scoring follows a requirement ledger that accepts a submission only when it meets every current goal and keeps every previously met requirement still in force.
For affordable evaluation, we distill our human-validated teacher judge into a 4B student for single-request tasks.
Across 20 methods, we find that even the strongest frontier models fail a large share of requests, open-weight models up to 31B parameters lag far behind, and few sequential-editing trajectories pass every step.
Moreover, self-revision often breaks already accepted drafts.
As a proof of concept, we use the student as the reward for reinforcement learning under teacher audits, which yields a small gain on Qwen3.8-27B.
By constructing this requirement-grounded benchmark, we provide a testbed for evaluating and improving how SVG models follow instructions while preserving existing designs.
Code, data, and the 4B student judge will be released upon acceptance.
\end{abstract}

\section{Introduction}
\label{sec:intro}

\begin{figure*}[t]
\centering
\includegraphics[width=\linewidth]{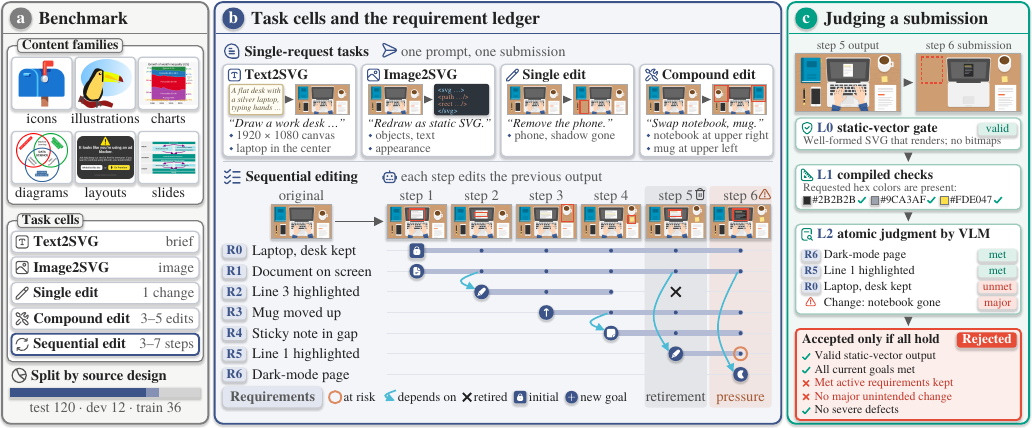}
\caption{\textbf{Overview of \bench.}
(a)~Six content families and five task cells, split by source design.
(b)~A laptop scene in the four single-request cells (reference solutions; red boxes mark edits) and in a six-step sequential edit, where each step edits the model's own previous output.
The ledger tracks requirements R0--R6 from their introducing step and rechecks every active one at each turn. Step~5 retires an earlier highlight requirement, while the dark mode in step~6 puts the yellow highlight at risk (orange ring).
(c)~A real step-6 submission (Gemini~3.8 Flash) passes $L_0$ and $L_1$ and meets the dark-mode goal, but $L_2$ rejects it because the notebook is missing and the laptop and desk are altered.}
\label{fig:teaser}
\end{figure*}

Scalable Vector Graphics (SVG) represents visual designs as structured code of shapes, paths, and text that both human designers and generative models iteratively revise.
Every revision must fulfill two demands at once: executing the new instruction while preserving what already works, such as chart labels, diagram connections, or slide alignment.
A model that recolors a bar but shifts the axis labels, or adds a node but detaches an arrow, produces a plausible image yet a broken design.
Evaluating SVG models thus requires checking explicit requirements, not appearance alone.

Current SVG evaluations fall short in three respects.
First, they focus on compact assets. Editing benchmarks rely mainly on emoji and icons~\cite{svgeditbench2024,svgeditbenchv2_2025,svgenius2025}, and while broader suites add diagrams, fonts, and illustrations~\cite{starvector2023,internsvg2025,vectorgym2026}, they rarely test charts, posters, or slides that couple dozens of elements through data and typography.
Second, they score each request in isolation. Unlike multi-turn evaluations of raster images and user interfaces~\cite{edival2025,evogenui2026}, SVG benchmarks do not chain edits on the model's own outputs, where early mistakes compound and requirements accumulate, shift, or retire.
Third, most assign each submission a single score from perceptual or geometric similarity~\cite{clip2021,oquab2024dinov2,wang2004ssim,svgeditbenchv2_2025}, composite similarity~\cite{svgauge2025}, or task-level ratings~\cite{svgscore2026,vectorgym2026}. Under such metrics, a visually polished rendering can still score well even when a required label is missing or a structural constraint fails.

We introduce \bench, a benchmark organized around a \emph{requirement ledger} (\cref{fig:teaser}).
Spanning 168 source designs across six content families, from icons to slides, \bench defines five task cells: Text2SVG, Image2SVG, single edit, compound edit, and sequential edit, which chains 3--7 turns on the model's own outputs (\cref{sec:bench}).
Each request is broken into atomic goals, and at every step the ledger tracks which requirements are active, which depend on prior edits, and which are retired by later requests.
A submission is accepted only if it is a valid static SVG ($L_0$), meets every current goal, preserves every previously met active requirement, and introduces no major unintended change or severe defect (\cref{sec:measure}).
Compiled deterministic checks ($L_1$) veto violations of exact properties, and a three-pass GPT-6.1 Sol teacher judge ($L_2$) labels each requirement met or unmet, agreeing with experts on 95.1\% of human-labeled requirements.
We distill this teacher into a single-GPU 4B student judge. It matches human labels nearly as well as the teacher on single-request tasks, but it misses silent regressions during sequential editing; accordingly, all main benchmark scores come from the teacher.

Evaluating 20 methods on the test split shows where current models fall short (\cref{sec:results}).
The leading frontier model achieves 66.8\% request acceptance, roughly double the strongest open-weight model up to 31B parameters, while learned SVG specialists pass almost none of their supported requests.
For the strongest open-weight model, valid SVG alone is not sufficient: it returns valid SVG for most requests yet leaves many requirements unmet.
In sequential editing, frontier models pass roughly half to over four fifths of individual steps, yet fewer than three in ten of their trajectories survive every step.
In Image2SVG reconstruction, high perceptual similarity coexists with low acceptance, and a non-learned tracer outperforms most frontier models.
Finally, letting a model revise its own draft for a fixed request often lowers acceptance, mostly by breaking already accepted outputs.

As a proof of concept, we also use the ledger to train an open-weight model (\cref{sec:train}).
Reinforcement learning on edits, rewarded by a further fine-tuned 4B student and audited periodically by the teacher to catch false positives, yields a small gain on Qwen3.8-27B on the test split.

Our contributions are:
\begin{itemize}[leftmargin=*,itemsep=1pt,topsep=2pt]
\item \textbf{A broad-coverage benchmark for stateful SVG generation and editing}: 823 tasks (600 test) and 3,960 atomic goals (2,840 test) across five cells. \bench features an explicit requirement lifecycle, sequential editing on the model's own outputs, and an author-reviewed reference trajectory for every edit task.
\item \textbf{A requirement-level measurement chain and compact judge}: a static-vector gate ($L_0$), compiled deterministic checks ($L_1$), and atomic judgments ($L_2$) validated by expert labels and controlled probes, with a distilled 4B student for single-GPU evaluation and teacher-audited RL.
\item \textbf{A diagnostic evaluation of 20 methods}: across frontier, open-weight, and specialized SVG models, we find that per-step errors compound over sequential edits, that visually similar Image2SVG reconstructions can be unfaithful, and that self-revision often breaks accepted drafts.
\end{itemize}

\section{Related Work}
\label{sec:related}

\begin{figure*}[t]
\centering
\includegraphics[width=\linewidth]{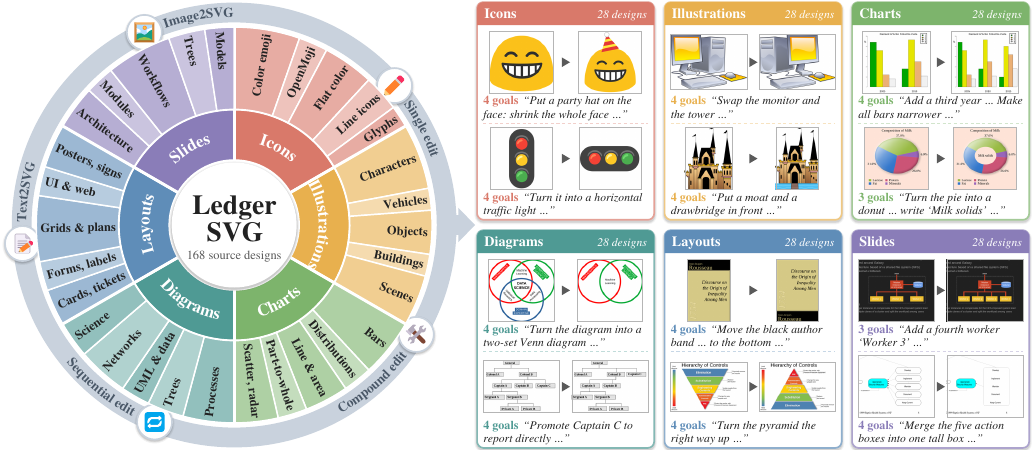}
\caption{\textbf{The \bench Gallery.} Left: the 168 source designs by content family (inner ring) and content type (outer ring); every test and development design yields one task in each of the five task cells (gray ring). Right: two compound-edit test tasks per family, showing the source, the reference solution, and the request (abridged); slide thumbnails are zoomed to the edited region.}
\label{fig:dataset}
\end{figure*}

\newcommand{\yes}{\checkmark}
\newcommand{\no}{--}
\newcommand{\half}{$\circ$}

\paragraph{SVG generation and editing benchmarks.}
SVG generation benchmarks evaluate renderings via reference or prompt similarity, judged compositional criteria, or executable checks for simple spatial relations~\cite{starvector2023,vgbench2024,unisvg2025,sgpgenbench2025}.
Multi-task suites add understanding and editing of icons~\cite{svgenius2025,internsvg2025}, and SArena extends generation to illustrations and chemical diagrams~\cite{internsvg2025}.
VectorGym collects expert-written edits of in-the-wild SVGs and scores each output against an annotated target using a judge~\cite{vectorgym2026}.
Other editing benchmarks build instructions from predefined emoji operations or pairs of similar graphics~\cite{svgeditbench2024,svgeditbenchv2_2025,vectoredits2025}, whereas Vector-Bench deterministically verifies requested repairs and unchanged nodes against a hidden target on 40 illustration tasks~\cite{vectorbench2026}.
GraphicDesignBench embeds SVG generation and style editing, including a small chart subset, within a broader design suite scored by pixel and code similarity~\cite{graphicdesignbench2026}.
All of these evaluate single-turn requests, mostly against a single reference (\cref{tab:related}); \bench extends coverage beyond diagrams to charts, layouts, and slides, and scores each request against its explicit requirements.

\begin{table}[t]
\caption{\textbf{Comparison with related benchmarks.}
$^\dagger$: SVG tasks only.
\emph{Ch./sl.}: charts and slides or layouts (\half: charts only).
\emph{Seq.}: edits on the model's own output.
\emph{Ledger}: carried and retired requirements (\half: turns judged as a whole).
\emph{Det.}: deterministic per-requirement checks of the output document.
\emph{Human}: sample-level agreement with human labels.}
\label{tab:related}
\centering
\footnotesize
\setlength{\tabcolsep}{2.2pt}
\renewcommand{\arraystretch}{1.1}
\resizebox{\linewidth}{!}{%
\begin{tabular}{@{}llccccccc@{}}
\toprule
Benchmark & Format & Ch./sl. & Gen. & Edit & Seq. & Ledger & Det. & Human \\
\midrule
SVGEditBench V2~\cite{svgeditbenchv2_2025} & SVG & \no & \no & \yes & \no & \no & \no & \no \\
SVGenius~\cite{svgenius2025} & SVG & \no & \yes & \yes & \no & \no & \no & \no \\
SArena~\cite{internsvg2025} & SVG & \no & \yes & \yes & \no & \no & \no & \no \\
VectorGym~\cite{vectorgym2026} & SVG & \half & \yes & \yes & \no & \no & \no & \yes \\
Vector-Bench~\cite{vectorbench2026} & SVG & \no & \no & \yes & \no & \no & \yes & \no \\
GraphicDesignBench~\cite{graphicdesignbench2026} & SVG$^\dagger$ & \half & \yes & \yes & \no & \no & \no & \no \\
\midrule
ChartEditBench~\cite{charteditbench2026} & Plot & \half & \no & \yes & \yes & \no & \yes & \no \\
EvoGenUI-Bench~\cite{evogenui2026} & UI & \half & \yes & \yes & \yes & \half & \no & \yes \\
EdiVal-Agent~\cite{edival2025} & Image & \no & \no & \yes & \yes & \no & \no & \yes \\
\midrule
\bench (ours) & SVG & \yes & \yes & \yes & \yes & \yes & \yes & \yes \\
\bottomrule
\end{tabular}}

\end{table}

\paragraph{Multi-turn and stateful editing.}
Outside SVG, EdiVal-Agent applies successive instructions to raster images and checks instruction following and consistency after each turn~\cite{edival2025}.
ChartEditBench chains five edits on the model's own plotting code, scoring each turn via code assertions and judged visual similarity while resetting non-rendering outputs to the last renderable state~\cite{charteditbench2026}.
EvoGenUI-Bench has models revise executable interfaces across five turns under persistent requirements, passing a step when judged scores reach a threshold and attributing regressions only post hoc on sampled failed transitions~\cite{evogenui2026}.
Concurrent benchmarks request edits to charts, webpages, diagrams, and slides from a rendered image alone, scoring requested changes and preservation separately~\cite{veriedit2026,vaobench2026}.
\bench instead tracks an explicit requirement lifecycle in SVG editing: carried requirements are rechecked at every judgeable step, retired ones are dropped, and invalid outputs propagate unchanged rather than reverting to the last valid state.

\paragraph{Metrics and judges.}
Rendering metrics such as contrastive language--image pre-training (CLIP)~\cite{clip2021}, DINOv2~\cite{oquab2024dinov2}, and structural similarity index measure (SSIM)~\cite{wang2004ssim}, along with composites such as SVGauge~\cite{svgauge2025}, compare outputs with prompts or reference images.
Text-to-image evaluators instead query a vision-language model (VLM) with questions derived from the prompt~\cite{tifa2023,dsg2024,vqascore2024,gecko2025}, or verify attributes, counts, and spatial relations with detectors and classifiers~\cite{geneval2023}, in some cases combined with question answering~\cite{t2icompbench2023}.
Language-model judges compare outputs or apply rubrics~\cite{mtbench2023,geval2023,prometheus2024}.
SVG-Score fine-tunes a VLM on human Text2SVG alignment ratings~\cite{svgscore2026}, and SVGEval trains a four-aspect perceptual scorer on expert ratings~\cite{svgeval2026}; both assign holistic ordinal ratings to an output.
In concurrent work, decomposed rubrics improve human agreement and serve as rewards for SVG and visual code~\cite{ruler2026,prismacoder2026}, while checklist-guided image-edit judgments are distilled into compact students~\cite{checkdistill2026}.
Our atomic judge also checks earlier edits, uses compiled evidence, and is validated on carried requirements.

\section{The \bench Benchmark}
\label{sec:bench}

\subsection{Content families and source-design splits}
\label{sec:bench:data}

\paragraph{Six content families.}
Our six content families (\cref{fig:dataset}), \emph{icons}, \emph{illustrations}, \emph{charts}, \emph{diagrams}, \emph{layouts}, and \emph{slides}, draw on Wikimedia Commons, open icon and emoji sets, the Vega-Lite example gallery, and openly licensed talks and presentation templates.
Icons stress compact geometry, illustrations depict objects and scenes, charts and diagrams couple elements through data and topology, and layouts and slides depend on typography and text that must not clip or overlap.
The non-icon families are also structurally far larger: an icon source has a median of 7 drawable elements versus 53 across the other 140 designs, 99 of which contain editable text (per-family statistics in Supp.~B).
We excluded sources with embedded bitmaps, unreadable text, or structure too simple to edit; all sources permit redistribution of derived tasks (licenses and selection criteria in Supp.~A).

\paragraph{Splits by source design.}
Tasks derived from one design share its visual structure, text, and often requirements, so we split by \emph{source design}, never by task.
The test split holds 120 designs (20 per family) with 600 tasks, 1,200 requests, and 2,840 atomic goals.
A development split of 12 designs (60 tasks, 311 goals) serves judge selection and calibration, and a training split of 36 designs (163 tasks, 809 goals) supplies judge-training data.

\subsection{Task cells and the requirement ledger}
\label{sec:bench:cells}

Each test and development design yields one task in each of five cells; training designs cover a subset (task schema and examples in Supp.~B).

\paragraph{Requests, goals, and requirements.}
A task is a sequence of one or more \emph{requests}, each a natural-language instruction for one turn.
Each request comes with \emph{goals}: atomic clauses judged met or unmet individually, specifying properties such as a label's text, an object's color, or its relative position.
Sequential edit tasks also carry \emph{initial requirements} that state what must be preserved from the source and remain in force unless a later request retires them; together with request goals, these form the \emph{requirements} tracked by the ledger.
For single and compound edits, preservation of the source is judged through unintended changes (\cref{sec:measure:chain}).
The model receives each request along with its goals and active requirements. This setting favors the model: every judged condition is stated in the prompt, so failures reflect execution and preservation, not unstated criteria.
Goals identify objects by visible label, color, or position rather than element IDs, so they apply to any submission.

\paragraph{Single-request cells.}
\emph{Text2SVG} provides a written brief with atomic goals.
\emph{Image2SVG} provides a source rendering (1,000 pixels on its longer side) and asks for a static-vector reconstruction without embedded bitmaps, judged on visible \emph{objects}, visible \emph{text}, and \emph{appearance}.
\emph{Single edit} applies one content-specific modification, such as changing a chart's data, rerouting a diagram arrow, or retitling a slide, while \emph{compound edit} requests 3--5 coupled structural changes in a single turn.

\paragraph{Sequential editing on the model's own outputs.}
\emph{Sequential edit} tasks chain 3--7 requests, where step $t$ edits the model's \emph{own} output from step $t-1$, so earlier mistakes propagate as in real workflows.
The conversation retains all prior requests but only the latest SVG, and each edit's output budget scales with the source length so the budget accommodates long designs (Supp.~B).

\paragraph{Requirement ledger.}
At every step $t$, the ledger records
\begin{enumerate*}[label=(\roman*)]
\item the \emph{current goals} $G_t$;
\item the \emph{active requirements} $R^{\text{active}}_t$ in force at step $t$, including those carried over from earlier steps;
\item \emph{dependencies}, goals on objects created or modified earlier, which can still fail when an upstream requirement failed at the previous step, since the trajectory is never reset; and
\item \emph{retirements}, earlier color, position, or label clauses superseded by a later request so following the new instruction is never penalized.
\end{enumerate*}
Every sequence includes at least one \emph{retirement step}, which revokes an earlier requirement, and one \emph{pressure step}: a broad change, such as a theme switch or recoloring, that would normally overwrite an earlier detail, yet the instruction explicitly requires keeping it.

\subsection{Construction and reference solutions}
\label{sec:bench:construct}

\paragraph{Construction.}
For each design, Claude Opus~5.5 drafted the Text2SVG brief and edit requests along with their goals, and built each reference solution via structure-aware operations on the source SVG, followed by automated render and visible-change gates (Supp.~B).
An author then reviewed every task on a page showing the source and rendered step-by-step references, rewriting and re-reviewing flagged tasks. Finally, an automated scan and a manual reread removed requirements that a later request contradicts.

\paragraph{Reference solutions.}
Every edit step comes with a constructed \emph{reference solution}, an SVG built to satisfy it.
In a sequence, each step's solution modifies that of the previous step, forming a complete trajectory that is designed to keep every active requirement met and gives each edit task an intended solution under the ledger.
References support reference-based metrics and supervised training, but no judge sees them and no reported score depends on them. Because an edit admits many valid realizations, similarity to one reference would penalize valid alternatives while rewarding near-copies that break a specified requirement.

\section{Requirement-Ledger Measurement}
\label{sec:measure}

\subsection{Three-stage measurement chain}
\label{sec:measure:chain}

\paragraph{$L_0$: static-vector artifact gate.}
A valid submission must be well-formed XML with a single \texttt{<svg>} root and contain no embedded bitmaps, scripts, animation, or external resources.
It must also render to a non-blank canvas in pinned headless Chromium with fixed fonts.

\paragraph{$L_1$: compiled deterministic measurements.}
Checks compiled from the requirement wording verify requested canvas dimensions, hex colors, and text literals in both the XML and its rendering.
For Image2SVG, an additional check verifies text visible in the input image.
Because each check tests only a necessary condition of a requirement, a failure marks that requirement \emph{unmet} outright, whereas a pass goes to the judge as evidence.
A text-layout probe flags clipped, overlapping, or illegibly small text as severe defects.
For transparency or unfilled geometry, the judge also receives an alpha-preserving checkerboard rendering.

\paragraph{$L_2$: atomic binary judgment.}
A vision-language judge receives the request, the rendered submission, the $L_1$ measurements, and, for edits, renderings of the input SVG and any referenced earlier states.
The judge labels each active requirement \emph{met}, \emph{unmet}, or \emph{uncertain}, without partial credit.
On edit tasks, it also lists unintended changes relative to the input SVG and rates each as \emph{minor} or \emph{major}.
Using a fixed checklist, it flags severe defects that block acceptance, such as unreadable overlapping text or off-canvas content; for edits, only newly introduced defects count.
It also records non-severe defects (e.g., misalignment or inconsistent stroke styles) and grades overall visual appeal as \emph{poor}, \emph{adequate}, or \emph{good}, though neither affects acceptance (prompt in Supp.~D).
Forty probe targets from 20 pairs, each varying a single controlled property, validate this $L_1$--$L_2$ design (Supp.~C): without $L_1$ evidence, the judge matches only 28 of 40 targets.

\subsection{Request acceptance}
\label{sec:measure:accept}

Let $s_t(\cdot)$ denote the requirement state after $L_1$ and $L_2$. Acceptance for request $t$ is
\begin{equation}
\begin{aligned}
A_t = \mathbb{I}\Big[\, & \text{valid}_t \;\land\; \forall g\in G_t:\ s_t(g)=\text{met} \\
& \land\; \forall r\in \big(R^{\text{met}}_{t-1}\cap R^{\text{active}}_{t}\big)\setminus G_t:\ s_t(r)=\text{met} \\
& \land\; \text{Major}_t=\emptyset \;\land\; \text{Severe}_t=\emptyset \,\Big],
\end{aligned}
\label{eq:accept}
\end{equation}
where $\mathbb{I}$ is the indicator, $\text{valid}_t$ means passing $L_0$, $R^{\text{met}}_{t-1}$ contains previously met requirements, and $\text{Major}_t$ and $\text{Severe}_t$ are the sets of major unintended changes and severe defects.
The third condition forbids \emph{regressions}: previously met requirements must remain met unless retired.
At the first step of a sequence, initial requirements count as \emph{met}.
Carried requirements already unmet before step $t$ do not count as regressions, though current goals that depend on them can still fail.
Per-step acceptance thus scores each transition and counts a break only at the step that causes it; trajectory acceptance requires every step to pass (\cref{sec:results:seq}).
Residual \emph{uncertain} judgments count as \emph{unmet}; treating them as \emph{met} gives the upper bound in Supp.~C.

\paragraph{Aggregation and uncertainty.}
We average acceptance over submissions within each task, tasks within each source design, and designs within each family, weighting the six families equally.
Per-cell scores restrict this average to tasks in a given cell.
Percentile confidence intervals use 2,000 bootstrap resamples of source designs per family to preserve within-design dependence.

\paragraph{Failure attribution and exclusions.}
We attribute each rejection to the first failed condition in \cref{eq:accept}, so acceptance and the five failure shares sum to one.
Invalid outputs count as rejections.
Requests with no model answer are excluded from the denominators, as are valid sequential outputs after an invalid one, which cannot be judged without the previous rendering or carried states (counts in Supp.~G).

\subsection{Teacher selection and a compact student judge}
\label{sec:measure:judge}

\paragraph{Teacher.}
Three experts with SVG design experience independently annotated 123 model outputs (675 requirements, Supp.~F).
We select GPT-6.1 Sol from seven candidates across six model families using 98 development outputs and 40 controlled probes, with field-wise majorities over three passes (Supp.~D).
It has the highest agreement on requirements (96.2\%) and visual appeal and matches all 40 probe targets; narrow margins over runner-up models make this an operational choice rather than a claim of superiority.
On 25 additional sequential steps annotated after teacher selection, it matches 92.9\% of requirement labels and 24 expert accept/reject decisions.
Over all 123 outputs, it agrees on 95.1\% of requirements and on 116 of 121 final decisions (95.9\%, $\kappa=0.87$; Supp.~E).

\paragraph{Student.}
We fine-tune Qwen3.5-4B and Qwen3.5-9B with low-rank adaptation (LoRA)~\cite{lora2021} on 1,583 teacher-labeled samples (\cref{tab:judge}).
We retain the 4B student, which fits on one 24\,GB RTX~4090; the 9B model needs two GPUs and still trails the teacher by about 15 points on sequential steps.
On non-sequential tasks, the 4B student agrees with humans on 92.0\% of requirements, close to the teacher's 96.3\%.
On sequential steps, human agreement drops to 73.1\% (versus 94.1\% for the teacher), primarily because the student marks broken earlier requirements as \emph{met}; routing only sequential steps to the teacher nearly closes the overall gap.

\begin{table}[t]
\caption{\textbf{Judge validation.} Agreement in percent.
Development results use the three-pass teacher as the reference; human agreement uses aggregated expert ratings.
Set sizes, per-category results, and decoding details are in Supp.~E.}
\label{tab:judge}
\centering
\small
\setlength{\tabcolsep}{3.2pt}
\setlength{\aboverulesep}{0pt}\setlength{\belowrulesep}{0pt}\renewcommand{\arraystretch}{1.12}
\begin{tabular}{l cccc}
\toprule
 & Teacher & 4B & 9B & 4B \\
\textbf{Evaluation set} & GPT-6.1 Sol & student & student & untrained \\
\midrule
\rowcolor{grpbg}\multicolumn{5}{l}{\textbf{\textit{Agreement with the teacher}}} \\
\midrule
All requirements & ref. & 86.5 & 87.2 & 48.9 \\
\quad Non-sequential & ref. & 89.7 & 89.7 & 52.9 \\
\quad Sequential steps & ref. & 72.8 & 76.4 & 31.6 \\
\midrule
\rowcolor{grpbg}\multicolumn{5}{l}{\textbf{\textit{Agreement with humans}}} \\
\midrule
All requirements & 95.1 & 81.5 & 84.9 & 52.0 \\
\quad Non-sequential & 96.3 & 92.0 & 91.6 & 56.5 \\
\quad Sequential steps & 94.1 & 73.1 & 79.5 & 48.4 \\
\midrule
\rowcolor{grpbg}\multicolumn{5}{l}{\textbf{\textit{Controlled probes}}} \\
\midrule
Probe targets & 100.0 & 75.0 & 80.0 & 47.5 \\
\bottomrule
\end{tabular}

\end{table}
\section{Experiments}
\label{sec:results}

\begin{table*}[t]
\caption{\textbf{Main results on the \bench test split} (120 designs, 600 tasks, 1,200 requests; request acceptance in \%, %
scored by the three-pass GPT-6.1 Sol teacher). Macro: overall acceptance across the five cells; aggregation and 95\% CIs follow \cref{sec:measure:accept}. %
Valid: share of submissions passing $L_0$; Goal sat.: mean share of active requirements met; Good: share of valid outputs whose overall visual appeal the teacher grades good (all three averaged over cells). %
Specialized systems are scored only on the cells they support (n/a); $^\dagger$non-learned tracer. Bold: best within each ranked group. %
Ours: Qwen3.8-27B after 50 GRPO steps with the 4B student as reward (\cref{sec:train}).}
\label{tab:main}
\centering
\small
\setlength{\tabcolsep}{2.6pt}
\newlength{\accw}\settowidth{\accw}{\footnotesize Image2SVG}\newlength{\diagw}\settowidth{\diagw}{\footnotesize Goal sat.}
\setlength{\aboverulesep}{0pt}\setlength{\belowrulesep}{0pt}\renewcommand{\arraystretch}{1.0}
\begin{tabular}{l *{5}{w{c}{\accw}} *{3}{w{c}{\diagw}} cc}
\toprule
 & \multicolumn{5}{c}{\textbf{Acceptance by task cell}} & \multicolumn{3}{c}{\textbf{Diagnostics}} & \multicolumn{2}{c}{\textbf{Overall}} \\
\cmidrule(lr){2-6}\cmidrule(lr){7-9}\cmidrule(l){10-11}
\textbf{Method} & {\footnotesize Text2SVG} & {\footnotesize Image2SVG} & {\footnotesize Single} & {\footnotesize Compound} & {\footnotesize Sequential} & {\footnotesize Valid} & {\footnotesize Goal sat.} & {\footnotesize Good} & {\footnotesize Macro} & {\footnotesize 95\% CI} \\
\midrule
\rowcolor{grpbg}\multicolumn{11}{l}{\textbf{\textit{Frontier models}}} \\
\midrule
GPT-5.6 Sol & 58.3 & \textbf{54.2} & 80.8 & 63.3 & \textbf{77.4} & \textbf{99.8} & \textbf{88.8} & 80.0 & \cellcolor{ovbg}\textbf{66.8} & \cellcolor{ovbg}{\scriptsize[62.6, 71.0]} \\
Grok 4.6 & \textbf{66.7} & 1.7 & \textbf{90.8} & \textbf{70.0} & 76.5 & 99.1 & 81.1 & \textbf{82.6} & \cellcolor{ovbg}61.1 & \cellcolor{ovbg}{\scriptsize[58.2, 64.2]} \\
DeepSeek-V4.1-Flash~\cite{deepseekv41_2026} & 56.7 & 21.7 & 84.2 & 66.7 & 73.2 & 97.4 & 80.3 & 77.3 & \cellcolor{ovbg}60.5 & \cellcolor{ovbg}{\scriptsize[57.2, 63.9]} \\
Gemini 3.8 Flash & 59.2 & 14.2 & 79.2 & 67.1 & 68.2 & 97.1 & 79.6 & 72.4 & \cellcolor{ovbg}57.6 & \cellcolor{ovbg}{\scriptsize[54.2, 61.0]} \\
Gemini 3.1 Pro & 48.3 & 15.8 & 82.5 & 65.8 & 66.9 & 95.4 & 77.9 & 69.5 & \cellcolor{ovbg}55.9 & \cellcolor{ovbg}{\scriptsize[52.5, 59.2]} \\
Qwen3.8-Flash & 46.7 & 26.7 & 70.0 & 55.0 & 63.0 & 96.2 & 76.1 & 68.3 & \cellcolor{ovbg}52.3 & \cellcolor{ovbg}{\scriptsize[48.5, 56.0]} \\
GPT-5.6 Terra & 42.5 & 43.3 & 64.2 & 42.5 & 68.6 & 99.3 & 82.5 & 65.0 & \cellcolor{ovbg}52.2 & \cellcolor{ovbg}{\scriptsize[48.0, 56.5]} \\
GLM-5.3-Flash~\cite{glm5_2026} & 50.8 & 13.3 & 75.8 & 50.8 & 60.0 & 95.6 & 74.0 & 68.4 & \cellcolor{ovbg}50.2 & \cellcolor{ovbg}{\scriptsize[46.5, 53.8]} \\
Claude Sonnet 5 & 43.3 & 1.7 & 80.0 & 47.5 & 62.0 & 96.1 & 72.0 & 59.4 & \cellcolor{ovbg}46.9 & \cellcolor{ovbg}{\scriptsize[43.9, 49.9]} \\
Claude Opus 4.6 & 37.5 & 2.5 & 78.3 & 50.8 & 65.2 & 96.2 & 71.9 & 61.8 & \cellcolor{ovbg}46.9 & \cellcolor{ovbg}{\scriptsize[43.6, 50.1]} \\
\midrule
\rowcolor{grpbg}\multicolumn{11}{l}{\textbf{\textit{Open-weight general VLMs}}} \\
\midrule
\rule[-5.4pt]{0pt}{17.6pt}Qwen3.8-27B + RL (ours) & \textbf{28.3} & 6.7 & \textbf{68.3} & \textbf{36.7} & 39.7 & 90.5 & \textbf{62.1} & 52.1 & \cellcolor{ovbg}\textbf{35.9} & \cellcolor{ovbg}{\scriptsize[32.6, 39.4]} \\
\midrule
\rule{0pt}{11.6pt}Qwen3.8-27B & 23.3 & \textbf{7.5} & \textbf{68.3} & 30.8 & 37.5 & \textbf{90.7} & 61.7 & \textbf{53.1} & \cellcolor{ovbg}33.5 & \cellcolor{ovbg}{\scriptsize[30.7, 36.5]} \\
Gemma-4-31B-it~\cite{gemma4_2026} & 14.2 & 1.7 & 58.3 & 17.5 & \textbf{45.9} & 90.0 & 55.2 & 36.4 & \cellcolor{ovbg}27.5 & \cellcolor{ovbg}{\scriptsize[24.7, 30.5]} \\
Mistral-Small-3.1-24B & 0.0 & 0.0 & 34.2 & 2.5 & 18.5 & 87.3 & 32.4 & 20.2 & \cellcolor{ovbg}11.0 & \cellcolor{ovbg}{\scriptsize[9.2, 12.9]} \\
Qwen3-VL-8B~\cite{qwen3vl2025} & 0.0 & 0.0 & 23.3 & 0.0 & 7.5 & 67.8 & 23.7 & 23.6 & \cellcolor{ovbg}6.2 & \cellcolor{ovbg}{\scriptsize[4.7, 7.8]} \\
GLM-4.6V-Flash & 0.8 & 0.0 & 9.2 & 0.8 & 2.5 & 48.5 & 12.6 & 22.7 & \cellcolor{ovbg}2.7 & \cellcolor{ovbg}{\scriptsize[1.6, 3.9]} \\
Qwen2.5-VL-7B~\cite{qwen25vl2025} & 0.0 & 0.0 & 5.0 & 0.0 & 2.9 & 57.1 & 11.9 & 15.2 & \cellcolor{ovbg}1.6 & \cellcolor{ovbg}{\scriptsize[0.8, 2.5]} \\
InternVL3.5-14B~\cite{internvl35_2025} & 0.0 & 0.0 & 3.3 & 0.0 & 0.9 & 33.0 & 7.3 & 7.0 & \cellcolor{ovbg}0.8 & \cellcolor{ovbg}{\scriptsize[0.3, 1.6]} \\
\midrule
\rowcolor{grpbg}\multicolumn{11}{l}{\textbf{\textit{Specialized SVG systems}}} \\
\midrule
VTracer$^\dagger$ & n/a & 40.8 & n/a & n/a & n/a & 100.0 & 55.0 & 40.0 & \cellcolor{ovbg}-- & \cellcolor{ovbg}-- \\
StarVector-8B~\cite{starvector2023} & n/a & 3.3 & n/a & n/a & n/a & 15.8 & 6.7 & 7.7 & \cellcolor{ovbg}-- & \cellcolor{ovbg}-- \\
OmniSVG-1.1-8B~\cite{omnisvg2025} & 0.0 & 0.8 & n/a & n/a & n/a & 87.1 & 6.2 & 2.2 & \cellcolor{ovbg}-- & \cellcolor{ovbg}-- \\
\bottomrule
\end{tabular}

\end{table*}

We evaluate 20 baseline methods and our trained model on the test split (\cref{tab:main}).
Ten are frontier models, including open-weight DeepSeek-V4.1-Flash and GLM-5.3-Flash; seven are open-weight general vision-language models with up to 31B parameters.
Three specialized methods are evaluated separately: the learned SVG models StarVector-8B and OmniSVG-1.1-8B and the non-learned tracer VTracer.
Each request is scored on one final submission with \cref{eq:accept}; inference settings are in Supp.~G.

\subsection{Main results}
\label{sec:results:main}

\paragraph{Even the best model fails a third of the requests.}
GPT-5.6 Sol leads with a macro acceptance of 66.8\%, and the other nine frontier models reach 47--61\%.
Qwen3.8-27B leads the seven open-weight base models at 33.5\%, while four remain below 7\%.
The learned SVG models pass at most 3.3\% of the requests they support.
Most frontier models perform best on single edits (64--91\%), where the source provides most of the structure.
Image2SVG shows their widest acceptance gap (1.7--54.2\%).
A second judge from another family, Claude Opus~5.5, is more lenient, mainly on Image2SVG, and reorders several methods, but it also accepts more requirements that the experts mark unmet (23 vs.\ 13 of 332); the teacher shows no detectable own-family advantage (Supp.~J).

\paragraph{Valid SVG is not sufficient.}
The frontier models and the three strongest open-weight models reach a cell-averaged validity of 87--100\%.
Qwen3.8-27B reaches a cell-averaged validity of 90.7\% and meets 61.7\% of its active requirements, yet only 33.5\% of its requests are accepted.
Partial credit would overstate how much of its output is usable.

\paragraph{Acceptance is not visual appeal.}
The teacher separately grades each valid submission for visual appeal (Good in \cref{tab:main}), which does not affect acceptance.
For each frontier model, 79--92\% of accepted submissions are graded good and at most eight are graded poor.
Appeal, however, does not imply correctness.
Grok~4.6 has the highest overall Good share (82.6\%), and 71.7\% of its valid Image2SVG reconstructions are graded good.
Yet only 1.7\% of its Image2SVG requests are accepted (\cref{sec:results:image}).

\subsection{Sequential editing: what the ledger catches}
\label{sec:results:seq}

\begin{figure}[t]
\centering
\includegraphics[width=\linewidth]{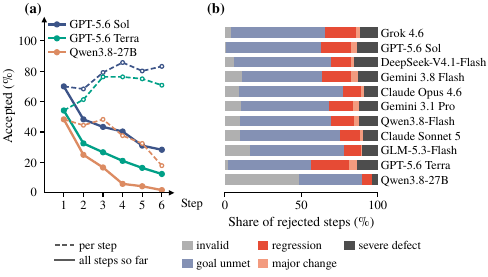}
\caption{\textbf{Sequential editing: steps pass, trajectories do not.}
(a)~Dashed: share of requests accepted at each step; solid: share of trajectories accepted at every step so far, where an invalid step fails its trajectory.
(b)~Rejected steps by the first condition of \cref{eq:accept} they fail.}
\label{fig:sequential}
\end{figure}

A per-step score hides how quickly trajectories fail (\cref{fig:sequential}(a)).
Frontier models pass 49--86\% of requests at each step, yet no model passes every step on more than 28.3\% of trajectories.
Grok~4.6 leads (34 of 120), followed by GPT-5.6 Sol at 27.5\%.
GPT-5.6 Terra trails Sol by 3--16 points per step, yet only 11.7\% of its trajectories pass every step, less than half of Sol's rate.
For Qwen3.8-27B, only 2 of 120 trajectories pass every step.

For frontier models, 52--68\% of rejected steps miss a current goal (\cref{fig:sequential}(b)).
A further 11--25\% are valid and meet every current goal yet violate a previously satisfied requirement still in force. Most of these steps fail no other condition, so checking only the current request would accept them, raising frontier per-step acceptance by 2.4--4.3\,pp and the best full-trajectory rate from 28.3\% to 33.3\% (Supp.~G).
Invalidity accounts for 48\% of rejected steps for Qwen3.8-27B but at most 16.5\% for any frontier model.

\subsection{Image reconstruction: similarity is not fidelity}
\label{sec:results:image}

\begin{figure}[t]
\centering
\includegraphics[width=\linewidth]{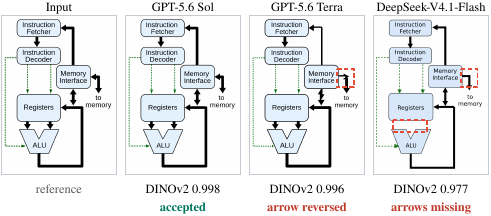}
\caption{\textbf{Similar is not correct.} One Image2SVG test task: all three frontier reconstructions reach a DINOv2 similarity of at least 0.977 to the input, but only GPT-5.6 Sol's is accepted. GPT-5.6 Terra reverses the arrow at the memory interface and DeepSeek-V4.1-Flash drops the arrows from the registers to the ALU (dashed boxes), so both fail the \emph{objects} goal.}
\label{fig:image}
\end{figure}

In Image2SVG, perceptual similarity and requirement satisfaction diverge.
The six frontier models with similarity scores (Supp.~G) reach mean DINOv2~\cite{oquab2024dinov2} similarities of 0.915--0.987 and mean SSIM~\cite{wang2004ssim} of 0.689--0.896, yet pass only 13.3--54.2\% of requests (\cref{fig:image}).
Most rejected reconstructions fail an \emph{objects} or \emph{text} goal.
Of the 116 tasks specifying both, GPT-5.6 Sol fails \emph{objects} on 36 and \emph{text} on 22.
VTracer reaches a mean SSIM of 0.962 and passes 40.8\% of requests, more than eight of the ten frontier models.
It distorts small glyphs and fails \emph{text} on 51 tasks.

The \emph{appearance} goal tolerates minor differences in stroke width, corner rounding, font shape, and position.
Its judgments matched the aggregated ratings of three independent experts on all 40 non-test outputs (Supp.~D).
GPT-5.6 Sol fails this goal on 29 of 120 tasks.
Grok~4.6 and Claude Sonnet~5 edit well but pass only 1.7\% of Image2SVG requests, mostly failing \emph{appearance} and \emph{objects}.
Editing skill thus does not carry over to reconstruction from pixels.

\subsection{Training an SVG model with the ledger}
\label{sec:train}

Unlike prior SVG rewards based on rendering similarity~\cite{rlrf2025,ctrls2026}, CLIP and aesthetic scores~\cite{reasonsvg2025}, geometric verifiers~\cite{geosvgrl2026}, discrepancy lists~\cite{visualerm2026}, or instance rubrics~\cite{ruler2026}, our reward uses teacher-audited requirement judgments.

\paragraph{Setup.}
We train Qwen3.8-27B with group relative policy optimization (GRPO)~\cite{deepseekmath2024} and LoRA~\cite{lora2021} on 606 edit tasks from a separate pool of 166 non-test source designs, sampling ${K=8}$ outputs for each of four tasks per step.
Rewards come from a fixed reward judge: the 4B student retrained with added teacher labels of SVG-model rollouts.
Output $y_k$ for task $x$ receives reward $R$ and group-centered advantage $\hat{A}_k$:
\begin{equation}
R(x,y) = R_{\text{valid}}(y)\,\big[R_{\text{req}}(x,y) + \lambda\,R_{\text{acc}}(x,y)\big],
\label{eq:reward}
\end{equation}
\begin{equation}
\hat{A}_k = R(x,y_k) - \tfrac{1}{K}\textstyle\sum_{j=1}^{K} R(x,y_j),
\label{eq:advantage}
\end{equation}
where $R_{\text{valid}}$ indicates passing $L_0$, $R_{\text{req}}$ is the share of active requirements met (probability ${\geq}\,0.3$), $R_{\text{acc}}$ indicates acceptance under \cref{eq:accept} (met probability ${\geq}\,0.9$), and $\lambda=0.5$.
We use the clipped GRPO objective with $\epsilon=0.2$ and no KL term (Supp.~I).

\begin{figure}[t]
\centering
\includegraphics[width=\linewidth]{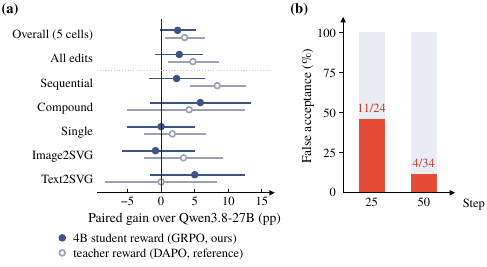}
\caption{\textbf{Training with the ledger.} (a) Paired test gain in macro acceptance over the base Qwen3.8-27B (95\% bootstrap CIs): 50 GRPO steps with the 4B student reward (ours) and 25 DAPO steps with the teacher reward (reference). (b) Reward-judge false acceptance in teacher audits: share of teacher-rejected outputs it accepted, among unique valid outputs; equal-reward groups give no training signal and are skipped.}
\label{fig:training}
\end{figure}

\paragraph{Teacher audits.}
To monitor exploitation of the learned reward, the teacher re-judges eight rollout groups every 25 steps: four with the highest reward and four sampled randomly.
At step 25, the reward judge accepted 11 of 24 outputs rejected by the teacher (\cref{fig:training}(b)).
We then removed tasks requiring centering or mirroring, where the reward judge was least reliable, and continued on the remaining 362 tasks (Supp.~I).
At step 50, it accepted 4 of 34 teacher-rejected outputs; we evaluate this checkpoint.

\paragraph{Results.}
Training raises macro acceptance from 33.5\% to 35.9\% (\cref{tab:main}).
The paired gain is $+2.5$\,pp overall and $+2.7$\,pp on edits (\cref{fig:training}(a)).
A reference using the same base and 362 tasks runs 25 steps of decoupled clip and dynamic sampling policy optimization (DAPO)~\cite{dapo2025}, rewarded by one teacher pass.
Edit acceptance rises by $+4.7$\,pp, mainly on sequential steps.
Because the teacher also evaluates the outputs, this gain is not independent evidence.

\subsection{Revision lowers acceptance}
\label{sec:results:revision}

\begin{figure}[t]
\centering
\includegraphics[width=\linewidth]{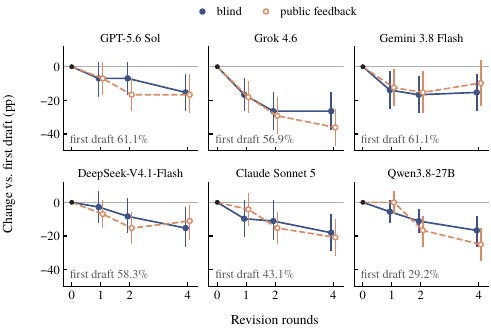}
\caption{\textbf{Revision lowers acceptance.} Paired change in acceptance against the shared first draft after one, two, and four revision rounds, with 95\% task bootstrap CIs.}
\label{fig:revision}
\end{figure}

This experiment uses 72 test tasks from 72 distinct source designs, three for each family and single-request cell.
Each model revises the same main-table draft four times, either \emph{blind} (only told to revise) or with \emph{public feedback}; invalid revisions are rejected without fallback.
Public feedback includes the rendering and automated canvas checks, but excludes the judge's verdicts (Supp.~H).
On these tasks, four blind rounds reduce the acceptance of all six models by 15 to 26\,pp (\cref{fig:revision}); GPT-5.6 Sol, for example, drops from 61.1\% to 45.8\%.
Each model turns between 14 and 21 accepted drafts into rejected submissions, while repairing only 2 to 6 rejected drafts.
After four rounds, public feedback never significantly beats blind revision and significantly lowers acceptance for Grok~4.6 ($-9.7$\,pp) and Qwen3.8-27B ($-8.3$\,pp).

\section{Conclusion and Limitations}
\label{sec:conclusion}

\bench evaluates SVG generation and editing through a ledger requiring submissions to meet current goals and preserve previously met requirements still in force.
The best frontier model reaches 66.8\% acceptance, yet no model passes every step on more than 28.3\% of sequential trajectories.
Up to 25\% of a frontier model's rejected steps meet all current goals but violate an earlier requirement; self-revision lowers acceptance for all six models tested.
A 4B student judges single requests on one GPU; as a reward, it gives Qwen3.8-27B a small gain (33.5\% to 35.9\%).

Absolute rates and some rankings depend on judge strictness, so we report the judge closest to the experts (Supp.~J); the student needs to track earlier requirements more reliably during sequential editing.
Extending reward training beyond the single model and seed studied here would test how well its gains generalize.

\section*{LLM Usage Statement}
We used Claude Opus~5.5 to draft the benchmark tasks and reference solutions, which the authors reviewed and revised (\cref{sec:bench:construct}).
Models used as judges, rewards, or generators of training data are part of the method and are described in \cref{sec:measure,sec:train} and Supp.~I.
We used Claude and OpenAI Codex to polish the language of the manuscript.
The authors take full responsibility for the paper and the benchmark.

{
    \small
    \bibliographystyle{ieeenat_fullname}
    \nocite{pptbench2026}
    \bibliography{main,arxiv_refs,model_refs}

\begin{thebibliography}{51}
\providecommand{\natexlab}[1]{#1}
\providecommand{\url}[1]{\texttt{#1}}
\expandafter\ifx\csname urlstyle\endcsname\relax
  \providecommand{\doi}[1]{doi: #1}\else
  \providecommand{\doi}{doi: \begingroup \urlstyle{rm}\Url}\fi

\bibitem[Bai et~al.(2025{\natexlab{a}})]{qwen25vl2025}
Shuai Bai et~al.
\newblock {Qwen2}.5-{VL} technical report.
\newblock \emph{arXiv preprint arXiv:2502.13923}, 2025{\natexlab{a}}.

\bibitem[Bai et~al.(2025{\natexlab{b}})]{qwen3vl2025}
Shuai Bai et~al.
\newblock {Qwen3-VL} technical report.
\newblock \emph{arXiv preprint arXiv:2511.21631}, 2025{\natexlab{b}}.

\bibitem[Cai et~al.(2026)Cai, Gao, Chen, Li, and Zheng]{checkdistill2026}
Yaqi Cai, Zuan Gao, Mengting Chen, Wei Li, and Bo Zheng.
\newblock {CheckDistill}: Adaptive checklist distillation for efficient
  distributional reward modeling in image editing.
\newblock \emph{arXiv preprint arXiv:2610.26740}, 2026.

\bibitem[Chen et~al.(2025)Chen, Dong, Xu, Wu, Tang, Zhang, Yan, Wu, Zhang, Hou,
  Shen, Lu, and Zhuang]{svgenius2025}
Siqi Chen, Xinyu Dong, Haolei Xu, Xingyu Wu, Fei Tang, Hang Zhang, Yuchen Yan,
  Linjuan Wu, Wenqi Zhang, Guiyang Hou, Yongliang Shen, Weiming Lu, and Yueting
  Zhuang.
\newblock {SVGenius}: Benchmarking {LLMs} in {SVG} understanding, editing and
  generation.
\newblock In \emph{Proceedings of the 33rd ACM International Conference on
  Multimedia}, pages 13289--13296, 2025.
\newblock arXiv:2506.03139.

\bibitem[Chen et~al.(2026{\natexlab{a}})Chen, Zhang, Zhang, Yu, Wang, Wang,
  Lin, Wang, Yang, Li, Lin, Xie, Leong, Wang, Wu, and Zhou]{edival2025}
Tianyu Chen, Yasi Zhang, Zhi Zhang, Peiyu Yu, Shu Wang, Zhendong Wang, Kevin
  Lin, Xiaofei Wang, Zhengyuan Yang, Linjie Li, Chung-Ching Lin, Jianwen Xie,
  Oscar Leong, Lijuan Wang, Ying~Nian Wu, and Mingyuan Zhou.
\newblock {EdiVal-Agent}: An object-centric framework for automated,
  fine-grained evaluation of multi-turn editing.
\newblock In \emph{International Conference on Learning Representations
  (ICLR)}, pages 114919--114965, 2026{\natexlab{a}}.

\bibitem[Chen et~al.(2026{\natexlab{b}})Chen, Zhang, Huang, Qiu, Zhang, Wen,
  and Liu]{sgpgenbench2025}
Yamei Chen, Haoquan Zhang, Yangyi Huang, Zeju Qiu, Kaipeng Zhang, Yandong Wen,
  and Weiyang Liu.
\newblock Symbolic graphics programming with large language models.
\newblock \emph{Transactions on Machine Learning Research}, 2026{\natexlab{b}}.

\bibitem[Cho et~al.(2024)Cho, Hu, Garg, Anderson, Krishna, Baldridge, Bansal,
  Pont-Tuset, and Wang]{dsg2024}
Jaemin Cho, Yushi Hu, Roopal Garg, Peter Anderson, Ranjay Krishna, Jason
  Baldridge, Mohit Bansal, Jordi Pont-Tuset, and Su Wang.
\newblock Davidsonian scene graph: Improving reliability in fine-grained
  evaluation for text-to-image generation.
\newblock In \emph{International Conference on Learning Representations
  (ICLR)}, pages 15625--15645, 2024.

\bibitem[Cipriano et~al.(2026)Cipriano, Zini, Schild, Teutschbein, Mimi,
  Cornia, Baraldi, and de~Melo]{svgscore2026}
Marco Cipriano, Leonardo Zini, Alexandra Schild, Valentin Teutschbein, Afsana
  Mimi, Marcella Cornia, Lorenzo Baraldi, and Gerard de Melo.
\newblock {SVG-Score}: Human-aligned evaluation of text-to-{SVG} generation.
\newblock \emph{arXiv preprint arXiv:2609.03806}, 2026.

\bibitem[{DeepSeek-AI}(2026)]{deepseekv41_2026}
{DeepSeek-AI}.
\newblock {DeepSeek-V4.1-Flash}: Pushing the limits of {KV} cache compression.
\newblock \emph{arXiv preprint arXiv:2609.19969}, 2026.

\bibitem[Deganutti et~al.(2026)Deganutti, Hirsch, Zhu, Seol, and
  Mehta]{graphicdesignbench2026}
Adrienne Deganutti, Elad Hirsch, Haonan Zhu, Jaejung Seol, and Purvanshi Mehta.
\newblock Graphic-design-bench: A comprehensive benchmark for evaluating {AI}
  on graphic design tasks.
\newblock \emph{arXiv preprint arXiv:2604.04192}, 2026.

\bibitem[{Gemma Team}(2026)]{gemma4_2026}
{Gemma Team}.
\newblock Gemma 4 technical report.
\newblock \emph{arXiv preprint arXiv:2607.02770}, 2026.

\bibitem[Ghosh et~al.(2023)Ghosh, Hajishirzi, and Schmidt]{geneval2023}
Dhruba Ghosh, Hannaneh Hajishirzi, and Ludwig Schmidt.
\newblock {GenEval}: An object-focused framework for evaluating text-to-image
  alignment.
\newblock In \emph{Advances in Neural Information Processing Systems
  (NeurIPS)}, pages 52132--52152, 2023.
\newblock arXiv:2310.11513.

\bibitem[{GLM-5 Team}(2026)]{glm5_2026}
{GLM-5 Team}.
\newblock {GLM-5}: from vibe coding to agentic engineering.
\newblock \emph{arXiv preprint arXiv:2602.15763}, 2026.

\bibitem[Guo et~al.(2026)Guo, Shi, Wang, Xiong, Sun, Li, and Li]{vaobench2026}
Shun Guo, Shuizhou Shi, Boao Wang, Wei Xiong, Siyu Sun, Jiangtong Li, and Jie
  Li.
\newblock Pixels or code? benchmarking instruction-guided visual artifact
  operation.
\newblock \emph{arXiv preprint arXiv:2610.16444}, 2026.

\bibitem[Gupta and Hebbar(2026)]{vectorbench2026}
Yug~Aditi Gupta and Prannay Hebbar.
\newblock Vector-bench: Can models surgically edit {SVG} code?
\newblock \emph{arXiv preprint arXiv:2607.19056}, 2026.

\bibitem[Hu et~al.(2022)Hu, Shen, Wallis, Allen-Zhu, Li, Wang, Wang, and
  Chen]{lora2021}
Edward~J. Hu, Yelong Shen, Phillip Wallis, Zeyuan Allen-Zhu, Yuanzhi Li, Shean
  Wang, Lu Wang, and Weizhu Chen.
\newblock {LoRA}: Low-rank adaptation of large language models.
\newblock In \emph{International Conference on Learning Representations
  (ICLR)}, 2022.

\bibitem[Hu et~al.(2023)Hu, Liu, Kasai, Wang, Ostendorf, Krishna, and
  Smith]{tifa2023}
Yushi Hu, Benlin Liu, Jungo Kasai, Yizhong Wang, Mari Ostendorf, Ranjay
  Krishna, and Noah~A. Smith.
\newblock {TIFA}: Accurate and interpretable text-to-image faithfulness
  evaluation with question answering.
\newblock In \emph{IEEE/CVF International Conference on Computer Vision
  (ICCV)}, pages 20349--20360, 2023.
\newblock arXiv:2303.11897.

\bibitem[Huang et~al.(2023)Huang, Sun, Xie, Li, and Liu]{t2icompbench2023}
Kaiyi Huang, Kaiyue Sun, Enze Xie, Zhenguo Li, and Xihui Liu.
\newblock {T2I-CompBench}: A comprehensive benchmark for open-world
  compositional text-to-image generation.
\newblock In \emph{Advances in Neural Information Processing Systems
  (NeurIPS)}, pages 78723--78747, 2023.
\newblock arXiv:2307.06350.

\bibitem[Kapadnis et~al.(2026)Kapadnis, Baghel, Naik, and
  Rosé]{charteditbench2026}
Manav~Nitin Kapadnis, Lawanya Baghel, Atharva Naik, and Carolyn Rosé.
\newblock {ChartEditBench}: Evaluating grounded multi-turn chart editing in
  multimodal language models.
\newblock \emph{arXiv preprint arXiv:2602.15758}, 2026.

\bibitem[Kim et~al.(2024)Kim, Shin, Cho, Jang, Longpre, Lee, Yun, Shin, Kim,
  Thorne, and Seo]{prometheus2024}
Seungone Kim, Jamin Shin, Yejin Cho, Joel Jang, Shayne Longpre, Hwaran Lee,
  Sangdoo Yun, Seongjin Shin, Sungdong Kim, James Thorne, and Minjoon Seo.
\newblock Prometheus: Inducing fine-grained evaluation capability in language
  models.
\newblock In \emph{International Conference on Learning Representations
  (ICLR)}, pages 29927--29962, 2024.

\bibitem[Kuchař et~al.(2026)Kuchař, Kadlčík, Spiegel, and
  Štefánik]{vectoredits2025}
Josef Kuchař, Marek Kadlčík, Michal Spiegel, and Michal Štefánik.
\newblock {VectorEdits}: A dataset and benchmark for instruction-based editing
  of vector graphics.
\newblock In \emph{Language Resources and Evaluation Conference (LREC)}, pages
  11119--11124, 2026.
\newblock arXiv:2506.15903.

\bibitem[Li et~al.(2025)Li, Yu, Wei, Dong, Lin, Yang, Wang, and
  Hao]{unisvg2025}
Jinke Li, Jiarui Yu, Chenxing Wei, Hande Dong, Qiang Lin, Liangjing Yang,
  Zhicai Wang, and Yanbin Hao.
\newblock {UniSVG}: A unified dataset for vector graphic understanding and
  generation with multimodal large language models.
\newblock In \emph{Proceedings of the 33rd ACM International Conference on
  Multimedia}, pages 13156--13163, 2025.
\newblock arXiv:2508.07766.

\bibitem[Li et~al.(2026)Li, Cai, Chen, and Wang]{geosvgrl2026}
Sifan Li, Yujun Cai, Hongkai Chen, and Yiwei Wang.
\newblock {GeoSVG-RL}: Geometry-aware reinforcement learning for
  layout-constrained text-to-{SVG} diagram generation.
\newblock \emph{arXiv preprint arXiv:2605.25447}, 2026.

\bibitem[Lin et~al.(2024)Lin, Pathak, Li, Li, Xia, Neubig, Zhang, and
  Ramanan]{vqascore2024}
Zhiqiu Lin, Deepak Pathak, Baiqi Li, Jiayao Li, Xide Xia, Graham Neubig,
  Pengchuan Zhang, and Deva Ramanan.
\newblock Evaluating text-to-visual generation with image-to-text generation.
\newblock In \emph{European Conference on Computer Vision (ECCV)}, pages
  366--384, 2024.
\newblock arXiv:2404.01291.

\bibitem[Liu et~al.(2023)Liu, Iter, Xu, Wang, Xu, and Zhu]{geval2023}
Yang Liu, Dan Iter, Yichong Xu, Shuohang Wang, Ruochen Xu, and Chenguang Zhu.
\newblock G-eval: {NLG} evaluation using {GPT-4} with better human alignment.
\newblock In \emph{Conference on Empirical Methods in Natural Language
  Processing (EMNLP)}, pages 2511--2522, 2023.
\newblock arXiv:2303.16634.

\bibitem[Liu et~al.(2026)Liu, Ding, Fang, Dai, Yang, Wang, Chen, Lin, and
  Zang]{visualerm2026}
Ziyu Liu, Shengyuan Ding, Xinyu Fang, Xuanlang Dai, Penghui Yang, Jiaqi Wang,
  Kai Chen, Dahua Lin, and Yuhang Zang.
\newblock Visual-{ERM}: Reward modeling for visual equivalence.
\newblock In \emph{Advances in Neural Information Processing Systems
  (NeurIPS)}, 2026.
\newblock To appear.

\bibitem[Nishina and Matsui(2024)]{svgeditbench2024}
Kunato Nishina and Yusuke Matsui.
\newblock {SVGEditBench}: A benchmark dataset for quantitative assessment of
  {LLM}'s {SVG} editing capabilities.
\newblock In \emph{CVPR Workshop on Graphic Design Understanding and
  Generation}, pages 8142--8147, 2024.

\bibitem[Nishina and Matsui(2025)]{svgeditbenchv2_2025}
Kunato Nishina and Yusuke Matsui.
\newblock {SVGEditBench} {V2}: A benchmark for instruction-based {SVG} editing.
\newblock \emph{arXiv preprint arXiv:2502.19453}, 2025.

\bibitem[Oquab et~al.(2024)]{oquab2024dinov2}
Maxime Oquab et~al.
\newblock {DINOv2}: Learning robust visual features without supervision.
\newblock \emph{Transactions on Machine Learning Research}, 2024.

\bibitem[Peng et~al.(2026)Peng, Xia, Wang, Ye, Ning, and Wen]{evogenui2026}
Yue Peng, Lanke Xia, Zihan Wang, Jiahao Ye, Ke Ning, and Hongyi Wen.
\newblock {EvoGenUI-Bench}: Evaluating {LLMs} as multi-turn generative {UI}
  assistants.
\newblock In \emph{Conference on Empirical Methods in Natural Language
  Processing (EMNLP)}, pages 26533--26549, 2026.

\bibitem[Radford et~al.(2021)Radford, Kim, Hallacy, Ramesh, Goh, Agarwal,
  Sastry, Askell, Mishkin, Clark, Krueger, and Sutskever]{clip2021}
Alec Radford, Jong~Wook Kim, Chris Hallacy, Aditya Ramesh, Gabriel Goh,
  Sandhini Agarwal, Girish Sastry, Amanda Askell, Pamela Mishkin, Jack Clark,
  Gretchen Krueger, and Ilya Sutskever.
\newblock Learning transferable visual models from natural language
  supervision.
\newblock In \emph{International Conference on Machine Learning (ICML)}, pages
  8748--8763, 2021.

\bibitem[Ran et~al.(2026)Ran, Zheng, Zhang, Lin, and Peng]{ruler2026}
Hangyu Ran, Yuhao Zheng, Yingying Zhang, Kevin~Qinghong Lin, and Han Peng.
\newblock {RULER}: Instance-aware rubric rewards for {SVG} generation.
\newblock \emph{arXiv preprint arXiv:2609.25270}, 2026.

\bibitem[Rodriguez et~al.(2026)Rodriguez, Zhang, Puri, Dai, Zhang, Lin,
  Pramanik, Xie, Rodriguez, Kaushik, Shariff, Rajeswar, Taslakian, Gella,
  Vazquez, Pal, and Pedersoli]{vectorgym2026}
Joan Rodriguez, Haotian Zhang, Abhay Puri, Haoran Dai, Tianyang Zhang, Meng
  Lin, Rishav Pramanik, Xiaoqing Xie, Marco~Terral Rodriguez, Darsh Kaushik,
  Aly Shariff, Sai Rajeswar, Perouz Taslakian, Spandana Gella, David Vazquez,
  Christopher Pal, and Marco Pedersoli.
\newblock {VectorGym}: A multi-task benchmark for {SVG} code generation,
  sketching and editing.
\newblock In \emph{Conference on Empirical Methods in Natural Language
  Processing (EMNLP)}, pages 19064--19091, 2026.

\bibitem[Rodriguez et~al.(2025{\natexlab{a}})Rodriguez, Puri, Agarwal, Laradji,
  Rodriguez, Rajeswar, Vazquez, Pal, and Pedersoli]{starvector2023}
Juan~A. Rodriguez, Abhay Puri, Shubham Agarwal, Issam~H. Laradji, Pau
  Rodriguez, Sai Rajeswar, David Vazquez, Christopher Pal, and Marco Pedersoli.
\newblock {StarVector}: Generating scalable vector graphics code from images
  and text.
\newblock In \emph{IEEE/CVF Conference on Computer Vision and Pattern
  Recognition (CVPR)}, pages 16175--16186, 2025{\natexlab{a}}.

\bibitem[Rodriguez et~al.(2025{\natexlab{b}})Rodriguez, Zhang, Puri, Feizi,
  Pramanik, Wichmann, Mondal, Samsami, Awal, Taslakian, Gella, Rajeswar,
  Vazquez, Pal, and Pedersoli]{rlrf2025}
Juan~A. Rodriguez, Haotian Zhang, Abhay Puri, Aarash Feizi, Rishav Pramanik,
  Pascal Wichmann, Arnab Mondal, Mohammad~Reza Samsami, Rabiul Awal, Perouz
  Taslakian, Spandana Gella, Sai Rajeswar, David Vazquez, Christopher Pal, and
  Marco Pedersoli.
\newblock Rendering-aware reinforcement learning for vector graphics
  generation.
\newblock In \emph{Advances in Neural Information Processing Systems
  (NeurIPS)}, pages 60496--60534, 2025{\natexlab{b}}.

\bibitem[Shao et~al.(2024)Shao, Wang, Zhu, Xu, Song, Bi, Zhang, Zhang, Li, Wu,
  and Guo]{deepseekmath2024}
Zhihong Shao, Peiyi Wang, Qihao Zhu, Runxin Xu, Junxiao Song, Xiao Bi, Haowei
  Zhang, Mingchuan Zhang, Y.~K. Li, Y. Wu, and Daya Guo.
\newblock {DeepSeekMath}: Pushing the limits of mathematical reasoning in open
  language models.
\newblock \emph{arXiv preprint arXiv:2402.03300}, 2024.

\bibitem[Sun et~al.(2026)Sun, Gong, Liu, Chen, Yin, Huang, Hu, Xiong, Xu, Tan,
  Bai, Shang, Li, Kao, Guo, Kong, and Gao]{prismacoder2026}
Qiushi Sun, Jingyang Gong, Yang Liu, Qiaosheng Chen, Zhangyue Yin, Zixian
  Huang, Hanxu Hu, Jing Xiong, Fangzhi Xu, Haochen Tan, Haoli Bai, Lifeng
  Shang, Xiaoguang Li, Ben Kao, Qipeng Guo, Lingpeng Kong, and Jiahui Gao.
\newblock {PrismaCoder}: Pushing the boundaries of open multimodal code
  intelligence through decomposed rubric synthesis.
\newblock \emph{arXiv preprint arXiv:2610.20538}, 2026.

\bibitem[Wang et~al.(2026{\natexlab{a}})Wang, Wei, Ma, Ding, Yin, Chen, and
  Zhang]{ctrls2026}
Haomin Wang, Qi Wei, Qianli Ma, Shengyuan Ding, Jinhui Yin, Kai Chen, and
  Hongjie Zhang.
\newblock Reliable reasoning in {SVG-LLMs} via multi-task multi-reward
  reinforcement learning.
\newblock In \emph{European Conference on Computer Vision (ECCV)}, pages
  658--675, 2026{\natexlab{a}}.

\bibitem[Wang et~al.(2026{\natexlab{b}})Wang, Yin, Wei, Zeng, Gu, Ye, Gao,
  Wang, Zhang, Li, Guo, Wang, Chen, Qiao, and Zhang]{internsvg2025}
Haomin Wang, Jinhui Yin, Qi Wei, Wenguang Zeng, Lixin Gu, Shenglong Ye,
  Zhangwei Gao, Yaohui Wang, Yanting Zhang, Yuanqi Li, Yanwen Guo, Wenhai Wang,
  Kai Chen, Yu Qiao, and Hongjie Zhang.
\newblock {InternSVG}: Towards unified {SVG} tasks with multimodal large
  language models.
\newblock In \emph{International Conference on Learning Representations
  (ICLR)}, pages 38649--38705, 2026{\natexlab{b}}.

\bibitem[Wang et~al.(2026{\natexlab{c}})Wang, Zhu, Yang, Hwan, and
  Nakayama]{veriedit2026}
Muyao Wang, Chen Zhu, Shiqi Yang, DongHyun Hwan, and Hideki Nakayama.
\newblock Beyond plausibility: Verifiable fine-grained image editing on
  structured assets.
\newblock \emph{arXiv preprint arXiv:2610.04381}, 2026{\natexlab{c}}.

\bibitem[Wang et~al.(2025)]{internvl35_2025}
Weiyun Wang et~al.
\newblock {InternVL3}.5: Advancing open-source multimodal models in
  versatility, reasoning, and efficiency.
\newblock \emph{arXiv preprint arXiv:2508.18265}, 2025.

\bibitem[Wang et~al.(2026{\natexlab{d}})Wang, Chi, Li, Hong, Shan, Gao, Yang,
  Zheng, Xiao, and Na]{pptbench2026}
Xiaoqiu Wang, Yizhe Chi, Wenyi Li, Deyao Hong, Zhihan Shan, Mingju Gao, Kaisen
  Yang, Youjie Zheng, Calvin Xiao, and Qinhuai Na.
\newblock {PPTBench}: Can coding agents reconstruct the visual world through
  structured, editable slides.
\newblock \emph{arXiv preprint arXiv:2609.29718}, 2026{\natexlab{d}}.

\bibitem[Wang et~al.(2026{\natexlab{e}})Wang, Chen, Chen, and Ni]{svgeval2026}
Yiming Wang, Ye Chen, Hanqi Chen, and Bingbing Ni.
\newblock {SVGEval}: A vision-grounded framework for perceptual-quality
  benchmarking and evaluation in text-to-{SVG} generation.
\newblock In \emph{European Conference on Computer Vision (ECCV)}, pages
  563--578, 2026{\natexlab{e}}.

\bibitem[Wang et~al.(2004)Wang, Bovik, Sheikh, and Simoncelli]{wang2004ssim}
Zhou Wang, Alan~C. Bovik, Hamid~R. Sheikh, and Eero~P. Simoncelli.
\newblock Image quality assessment: From error visibility to structural
  similarity.
\newblock \emph{IEEE Transactions on Image Processing}, 13\penalty0
  (4):\penalty0 600--612, 2004.

\bibitem[Wiles et~al.(2025)Wiles, Zhang, Albuquerque, Kajić, Wang,
  Bugliarello, Onoe, Papalampidi, Ktena, Knutsen, Rashtchian, Nawalgaria,
  Pont-Tuset, and Nematzadeh]{gecko2025}
Olivia Wiles, Chuhan Zhang, Isabela Albuquerque, Ivana Kajić, Su Wang,
  Emanuele Bugliarello, Yasumasa Onoe, Pinelopi Papalampidi, Ira Ktena, Chris
  Knutsen, Cyrus Rashtchian, Anant Nawalgaria, Jordi Pont-Tuset, and Aida
  Nematzadeh.
\newblock Revisiting text-to-image evaluation with {Gecko}: On metrics,
  prompts, and human rating.
\newblock In \emph{International Conference on Learning Representations
  (ICLR)}, pages 272--287, 2025.

\bibitem[Xing et~al.(2026)Xing, Xue, Guan, Zhang, Xu, and Yu]{reasonsvg2025}
Ximing Xing, Ziteng Xue, Yandong Guan, Jing Zhang, Dong Xu, and Qian Yu.
\newblock Reason-{SVG}: Enhancing structured reasoning for vector graphics
  generation with reinforcement learning.
\newblock In \emph{IEEE/CVF Conference on Computer Vision and Pattern
  Recognition (CVPR)}, 2026.
\newblock arXiv:2505.24499.

\bibitem[Yang et~al.(2025)Yang, Cheng, Chen, Zeng, Yin, Zhang, Wang, Yu, Ma,
  and Jiang]{omnisvg2025}
Yiying Yang, Wei Cheng, Sijin Chen, Xianfang Zeng, Fukun Yin, Jiaxu Zhang, Liao
  Wang, Gang Yu, Xingjun Ma, and Yu-Gang Jiang.
\newblock {OmniSVG}: A unified scalable vector graphics generation model.
\newblock In \emph{Advances in Neural Information Processing Systems
  (NeurIPS)}, pages 113670--113696, 2025.

\bibitem[Yu et~al.(2025)Yu, Zhang, Zhu, Yuan, Zuo, Yue, et~al.]{dapo2025}
Qiying Yu, Zheng Zhang, Ruofei Zhu, Yufeng Yuan, Xiaochen Zuo, Yu Yue, et~al.
\newblock {DAPO}: An open-source {LLM} reinforcement learning system at scale.
\newblock In \emph{Advances in Neural Information Processing Systems
  (NeurIPS)}, pages 113222--113244, 2025.

\bibitem[Zheng et~al.(2023)Zheng, Chiang, Sheng, Zhuang, Wu, Zhuang, Lin, Li,
  Li, Xing, Zhang, Gonzalez, and Stoica]{mtbench2023}
Lianmin Zheng, Wei-Lin Chiang, Ying Sheng, Siyuan Zhuang, Zhanghao Wu, Yonghao
  Zhuang, Zi Lin, Zhuohan Li, Dacheng Li, Eric~P. Xing, Hao Zhang, Joseph~E.
  Gonzalez, and Ion Stoica.
\newblock Judging {LLM-as-a-Judge} with {MT-Bench} and chatbot arena.
\newblock In \emph{Advances in Neural Information Processing Systems
  (NeurIPS)}, pages 46595--46623, 2023.
\newblock arXiv:2306.05685.

\bibitem[Zini et~al.(2026)Zini, Frigieri, Aloscari, Generali, Dodi, Dosen, and
  Baraldi]{svgauge2025}
Leonardo Zini, Elia Frigieri, Sebastiano Aloscari, Marcello Generali, Lorenzo
  Dodi, Robert Dosen, and Lorenzo Baraldi.
\newblock {SVGauge}: Towards human-aligned evaluation for {SVG} generation.
\newblock In \emph{International Conference on Image Analysis and Processing
  (ICIAP 2025)}, pages 181--193, 2026.

\bibitem[Zou et~al.(2024)Zou, Cai, Zhang, and Lee]{vgbench2024}
Bocheng Zou, Mu Cai, Jianrui Zhang, and Yong~Jae Lee.
\newblock {VGBench}: Evaluating large language models on vector graphics
  understanding and generation.
\newblock In \emph{Conference on Empirical Methods in Natural Language
  Processing (EMNLP)}, pages 3647--3659, 2024.
\newblock arXiv:2407.10972.

\end{thebibliography}
}
\clearpage
\setcounter{page}{1}
\maketitlesupplementary
\appendix

\definecolor{promptA}{RGB}{54,95,160}
\definecolor{promptB}{RGB}{176,82,52}
\definecolor{promptC}{RGB}{46,125,96}
\definecolor{promptD}{RGB}{116,78,160}
\definecolor{promptE}{RGB}{160,112,30}
\newcommand{\pid}[1]{{\color{\promptcolor!75!black}#1}}
\newcommand{\promptfont}{\fontfamily{txtt}\selectfont\footnotesize\hyphenchar\font=-1 }
\newbox\promptpar \newbox\promptline \newbox\promptlines
\newlength{\promptinner}
\newcommand{\promptstrip}[1]{\hbox{{\color{\promptcolor}\vrule width 1.8pt}%
  {\setlength{\fboxsep}{0pt}\colorbox{\promptcolor!7!white}{\hbox to \dimexpr\linewidth-1.8pt\relax{\hskip 5pt
  \vrule width 0pt height 7.1pt depth 2.6pt#1\hss}}}}}
\newcommand{\promptpad}{\hbox{{\color{\promptcolor}\vrule width 1.8pt height 3pt depth 0pt}%
  {\color{\promptcolor!7!white}\vrule width \dimexpr\linewidth-1.8pt\relax height 3pt depth 0pt}}}
\newcount\promptN \newcount\promptT \newif\ifpromptfirst \newif\ifpromptlast
\newcommand{\promptlast}{\global\promptlasttrue}
\newcount\promptW
\newcommand{\promptgap}{\promptW=\ifpromptlast3\else2\fi\relax
  \ifnum\promptT=1 \ifpromptfirst\nobreak\else\ifpromptlast\ifnum\promptN<3 \nobreak\fi\fi\fi
  \else\ifnum\promptT<3 \nobreak\else\ifnum\numexpr\promptN-\promptT+1\relax<\promptW\nobreak\fi\fi\fi
  \vskip 0pt minus 0.5pt\relax}
\newcommand{\promptpara}[1]{\setlength{\promptinner}{\dimexpr\linewidth-1.8pt-10pt\relax}%
  \setbox\promptpar=\vbox{\ifdefined\nolinenumbers\nolinenumbers\fi\hsize=\promptinner\promptfont\raggedright
    \parindent=0pt\leavevmode#1\par\global\promptN=\prevgraf}%
  \global\promptT=\promptN
  \setbox\promptpar=\vbox{\unvbox\promptpar\global\setbox\promptlines=\vbox{}%
    \loop\unskip\unpenalty\setbox\promptline=\lastbox\ifhbox\promptline
      \global\setbox\promptlines=\vbox{\offinterlineskip\promptgap\promptstrip{\box\promptline}\unvbox\promptlines}%
      \global\advance\promptT by -1 \repeat}%
  \nointerlineskip\unvbox\promptlines\global\promptfirstfalse}
\newcommand{\promptstart}[2]{\par\vspace{7pt}\def\promptcolor{#1}\global\promptfirsttrue\global\promptlastfalse%
  \hbox{\setlength{\fboxsep}{0pt}\colorbox{#1}{\hbox to \linewidth{\vrule width 0pt height 9pt depth 3.5pt\hskip 5pt
  \color{white}\promptfont\bfseries #2\hskip 5pt}}}\nopagebreak\nointerlineskip\promptpad\nopagebreak}
\newcommand{\promptitem}[1]{\promptpara{\leftskip=1em\relax\leavevmode\llap{\makebox[1em][l]{\color{\promptcolor}\textbullet}}#1}}
\newcommand{\promptlead}[1]{\promptpara{#1}}
\newcommand{\promptend}{\nopagebreak\nointerlineskip\promptpad\vspace{7pt}}

\section{Data sources and licenses}
\label{sec:supp:sources}

\begin{table*}[t]
\caption{\textbf{Source collections.} $^\ast$OpenMoji, Noto Emoji, Twemoji, Fluent UI Emoji, Heroicons, Tabler, Phosphor, Lucide, Bootstrap Icons, Iconoir, Icons8 Flat Color, and Fluent UI System Icons. The per-design source URL, license, and modifications are part of the released metadata.}
\label{tab:supp:collections}
\centering
\small
\setlength{\tabcolsep}{9pt}
\begin{tabular}{@{}l l r l@{}}
\toprule
Collection & Families & Designs & Licenses \\
\midrule
Wikimedia Commons & all six & 119 & CC0, public domain, CC BY, CC BY-SA \\
Open icon and emoji sets$^\ast$ & icons & 21 & MIT, ISC, Apache-2.0, CC BY, CC BY-SA \\
Zenodo talks & slides & 13 & CC BY 4.0 \\
Figshare talks & slides & 9 & CC BY 4.0 \\
Presentation templates & slides & 4 & MIT \\
Vega-Lite example gallery & charts & 2 & BSD-3-Clause \\
\midrule
Total & & 168 & \\
\bottomrule
\end{tabular}
\end{table*}

\paragraph{Collections and licenses.}
All 168 source designs come from existing SVG files or slide pages. We selected sources whose published license terms permit redistribution and derivative works (\cref{tab:supp:collections}).
For every design, we record the source URL, its license designation, and our modifications. For Noto Emoji artwork, the license designation follows the terms that the upstream README gives for image resources.
We excluded collections whose terms forbid use for AI training or evaluation, as well as trademarks, logos, and assets with unclear rights.

\paragraph{Selection.}
We chose designs that a person would plausibly edit: recognizable icons, illustrations of objects and scenes, charts with real data, diagrams, layouts such as posters, tickets, and calendars, and slides.
We excluded designs with embedded bitmaps, with text that is unreadable at the rendered size, or with structure too simple to support several edits.
We also excluded sources so large that a sequence with its history would exceed a 131,072-token context.
To keep the set diverse, we avoided color or text variants of a single template and drew from a range of authors.
We also avoided national and regional flags and abstract geometric patterns in favor of designs with a practical purpose.
Each family has 28 designs, split 20/2/6 into the test, development, and training splits.

\paragraph{Slides.}
Slide designs are whole pages with a title area and a structured body, drawn from Zenodo, Figshare, Wikimedia Commons, and presentation templates.
Following the selection criteria of PPTBench~\cite{pptbench2026}, we kept flowcharts, system architectures, and module diagrams.
We excluded pages that are not structural diagrams, contain too little logic (fewer than about eight nodes and connections), have unreadable text, show cropping or rendering defects, or have ambiguous connectors.
The 20 test slides span several domains, with at most three pages per domain and one page per author.
They also cover a range of diagram conventions: branching and looping flows, layered architectures, timelines, swimlanes, state machines, and module diagrams with formula labels.
We converted PDF pages to SVG with PyMuPDF and kept text as \texttt{<text>} elements, so that text checks and text edits apply.

\paragraph{Modifications.}
We modified a source only where a self-contained static SVG required it. Typical modifications remove an unused reference to a local bitmap left by a drawing tool or clean up a converted PDF page.
Each modification is recorded, and the unmodified versions are kept with the metadata.

\paragraph{Release.}
Upon acceptance, we will release the benchmark data with the reference solutions, the measurement code, the judge prompt, and the weights of the 4B student judge.

\section{Benchmark construction and statistics}
\label{sec:supp:construct}

\subsection{Source designs}
\label{sec:supp:construct:sources}

\begin{table}[t]
\caption{\textbf{Source designs by family} (168 designs). Medians of file size, drawable elements (shapes, paths, text, and \texttt{<use>}), distinct element types, and \texttt{<text>} elements; With text: designs with at least one \texttt{<text>} element.}
\label{tab:supp:sources}
\centering
\small
\setlength{\tabcolsep}{2.2pt}
\begin{tabular}{@{}l ccc cccc c@{}}
\toprule
 & \multicolumn{3}{c}{Designs} & Size & Draw. & Elem. & Text & With \\
\cmidrule(lr){2-4}
Family & Test & Dev & Train & (KB) & elem. & types & elem. & text \\
\midrule
Icons & 20 & 2 & 6 & 1.6 & 7 & 3 & 0 & 1 \\
Illustrations & 20 & 2 & 6 & 16.7 & 31.5 & 13 & 0 & 2 \\
Charts & 20 & 2 & 6 & 10.8 & 55 & 8 & 16 & 26 \\
Diagrams & 20 & 2 & 6 & 14.1 & 44 & 10.5 & 12.5 & 24 \\
Layouts & 20 & 2 & 6 & 18.9 & 47.5 & 11 & 6.5 & 19 \\
Slides & 20 & 2 & 6 & 12.3 & 77.5 & 4 & 24 & 28 \\
\midrule
All & 120 & 12 & 36 & 11.3 & 44 & 7 & 7.5 & 100 \\
\bottomrule
\end{tabular}
\end{table}

\Cref{tab:supp:sources} summarizes the structure of the 168 source designs.
Icons are small, with a median of 7 drawable elements, and only one icon contains text.
The other families have a median of 53 drawable elements, and 99 of their 140 designs contain editable text.

\subsection{Tasks and requirements}
\label{sec:supp:construct:tasks}

\begin{table}[t]
\caption{\textbf{Test split by task cell} (120 designs). Goals are the atomic clauses of each request; sequential tasks also carry initial requirements (not counted here).}
\label{tab:supp:tasks}
\centering
\small
\setlength{\tabcolsep}{3pt}
\begin{tabular}{@{}l cccc@{}}
\toprule
Cell & Tasks & Requests & Goals & Goals/request \\
\midrule
Text2SVG & 120 & 120 & 685 & 5.7 \\
Image2SVG & 120 & 120 & 356 & 3.0 \\
Single edit & 120 & 120 & 186 & 1.6 \\
Compound edit & 120 & 120 & 456 & 3.8 \\
Sequential edit & 120 & 720 & 1,157 & 1.6 \\
\midrule
All & 600 & 1,200 & 2,840 & 2.4 \\
\bottomrule
\end{tabular}
\end{table}

Every test and development design yields five tasks, one per cell (\cref{tab:supp:tasks}).
A task lists its requests in order.
Each request has an instruction, its goals, the kinds of edit it makes, and the earlier requirements it retires; a goal may name the earlier goals it depends on.
Sequential tasks also list initial requirements on the source.
On the test split:
\begin{itemize}
\item Of the 120 sequential tasks, 101 have 6 requests, 12 have 7, and 7 have 3 to 5, for 720 requests in total.
They carry 252 initial requirements (two per task in 102 tasks), and 483 goals depend on an earlier goal. Every sequence retires earlier requirements at one step, or at two steps in four sequences.
\item Of the 120 compound edits, 94 ask for four coupled changes, 25 for three, and one for five.
\item Each edit request is tagged with one or more of six edit kinds: adding, removing, or replacing objects (508 requests), geometry and layout (259), text and data (238), relations and structure (205), attributes and style of selected objects (128), and global style (90).
\end{itemize}

\paragraph{Example.}
The sequential task on an OpenMoji house icon begins as follows (goals in italics):
\begin{enumerate}[label=\arabic*.,leftmargin=*,itemsep=0pt]
\item Add a small canopy over the door: a red (\#EA5A47) triangle with a black outline of width 2, its base just above the top of the door and a little wider than the door on both sides.
\emph{A red (\#EA5A47) triangular canopy with a black outline sits just above the door and overhangs it on both sides.}
\item Widen the door from 9 to 12 units, keeping its left edge, top and bottom; its black outline follows the new edge. The canopy must still overhang the wider door on both sides.
\emph{The door is 12 units wide, with its original left edge, top and bottom, and its outline follows the new edge.}
\item Add a round yellow (\#FCD34D) doorknob with no outline on the right half of the widened door, at about two thirds of its height from the top.
\emph{A round yellow (\#FCD34D) doorknob with no outline sits on the right half of the door} (depends on step~2).
\end{enumerate}
At step~3, the canopy goal of step~1 is still active and is checked again, and the doorknob goal is recorded as depending on the widened door.
Step~5 replaces the triangular canopy with a flat awning and retires the canopy goal, so the triangle no longer has to be kept.

\begin{figure}[!ht]
\centering
\includegraphics[width=\linewidth]{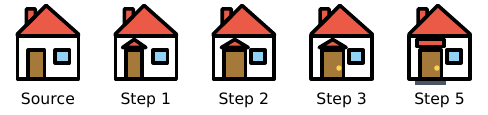}
\caption{The OpenMoji house and the reference edits at steps 1, 2, 3, and 5 (CC BY-SA 4.0).}
\label{fig:supp:house-steps}
\end{figure}

\subsection{Construction}
\label{sec:supp:construct:pipeline}

Tasks were written in batches.
For each design, Claude Opus~5.5 drafted the Text2SVG brief, the edit requests, and their goals. It also built a reference solution for every edit step by editing the structure of the source SVG.
Each batch then had to pass four automated gates:
\begin{enumerate*}[label=(\roman*)]
\item each reference step parses, contains no forbidden element or external resource, and renders in the pinned renderer;
\item consecutive reference steps differ visibly (on an unchanged canvas, at least 24 pixels change by more than 20 intensity levels), which excludes edits that change only invisible markup;
\item each sequence, with its history and the open-weight output budget, is estimated to fit in a 131,072-token context; and
\item each goal is classified as either checkable by an $L_1$ measurement or visual only.
\end{enumerate*}
An author then reviewed every task on a page showing the source and the rendered reference of every step, and marked requirements that were unclear, infeasible, or ambiguous.
Flagged tasks were rewritten and reviewed again before the batch was finalized.

Requirements stay active until they are retired or the sequence ends. A goal that fixes a color, label, position, or count changed by a later step would fail a correct trajectory unless the goal is retired or reworded.
We found such goals with an automated scan followed by a step-by-step reread of every test sequence, and removed or reworded them.

\subsection{Reference solutions}
\label{sec:supp:construct:references}

We submitted every test reference solution to the measurement chain as if it were a model output. We then inspected each rejected edit step, using its rendering, the teacher's reasons, and the values in the SVG.
Where a rejection revealed a defect in the reference, Claude Opus~5.5 rebuilt that step (and, in a sequence, the later steps that build on it), and an author reviewed the rebuilt steps again.
When judging a model submission, the judge receives no reference solution, and only model submissions enter the reported scores (\cref{sec:bench:construct}).

\subsection{Output budgets}
\label{sec:supp:construct:budget}

An edit must reproduce the whole source SVG, so its budget grows with the source.
For a source of $s$ tokens (Qwen3 tokenizer), an edit request receives
\begin{equation}
B_{\text{edit}} = B + \max\big(0,\; 1024\,\lceil 1.3\,s/1024\rceil - 24{,}576\big)
\end{equation}
tokens, where $B$ is the base budget of the method (49,152 tokens for frontier models and 24,576 for open-weight models; \cref{sec:supp:results:settings}).
The extra term is nonzero for 42 of the 600 test tasks and raises the budget to at most 66,560 tokens for open-weight models and 91,136 for frontier models.

\section{Measurement chain details}
\label{sec:supp:chain}

\subsection{Rendering and the \texorpdfstring{$L_0$}{L0} gate}
\label{sec:supp:chain:l0}

Every SVG is rendered in headless Chromium driven by Playwright~1.34, with JavaScript disabled, device scale factor~1, a white page background, and the English locale.
The canvas is scaled so that its longer side is 1,000 pixels. Content outside the canvas is clipped, even if the SVG asks for visible overflow.
We fix the fonts of the rendering environment, including Noto Sans CJK SC and the Liberation families, to keep text metrics consistent across runs.

A submission is valid if all of the following hold.
\begin{enumerate*}[label=(\roman*)]
\item The response contains an SVG document that parses as XML and whose root element is \texttt{<svg>}.
\item It contains no \texttt{<script>}, \texttt{<foreignObject>}, \texttt{<image>}, \texttt{<animate>}, \texttt{<animateTransform>}, \texttt{<animateMotion>}, or \texttt{<set>} element.
\item Rendering requests no external resource; such requests are blocked, and any attempt invalidates the submission.
\item The canvas has a positive finite size.
\item The rendering is not blank (a single color).
\end{enumerate*}

\subsection{\texorpdfstring{$L_1$}{L1} measurements}
\label{sec:supp:chain:l1}

$L_1$ checks are compiled from the wording of each requirement and test only what a program can decide without vision.
Each check yields either \emph{fail}, which marks the requirement unmet before the judge is consulted, or \emph{no decision}, in which case its measured values reach the judge as evidence.
The canvas-only case below is the only exception.
\begin{itemize}
\item \emph{Canvas size.} A requirement that states the canvas dimensions is checked against the native SVG canvas, not against the pixel size of the screenshot.
A requirement that consists only of an orientation and a size (e.g., ``the poster is portrait, 503 by 754'') is marked met when the canvas matches exactly, and this decision is never shown to the judge.
\item \emph{Hex colors.} For every hex color that a requirement names, the check counts the pixels of exactly that color in the rendering.
It fails when no pixel has the color and the SVG never paints with it. If the SVG paints with the color but no pixel shows it exactly (e.g., because of opacity or a gradient), the check makes no decision.
\item \emph{Text literals.} The check searches the text elements of the SVG for the literal strings extracted from a requirement and fails if any of them is absent.
Strings that the request replaces are reported as stale if they remain.
If the SVG has no text elements, for example because it draws its lettering as paths, the check makes no decision.
\item \emph{Visible text in Image2SVG.} The text requirement of an Image2SVG task is checked against a curated list of the strings visible in the source rendering.
The check fails if a string is missing or if the output adds text that is not in the list.
\end{itemize}
The requirement checks report measured sizes, color counts, or text matches without locating the affected objects. In our development experiments, giving the judge coordinates or change maps lowered its accuracy.

\paragraph{Text-layout probe.}
On the laid-out page from which the screenshot is taken, the probe reads the bounding box and font size of every \texttt{<text>} element.
Text is \emph{clipped} if less than 90\% of its box lies inside the canvas, and \emph{illegible} if its rendered size is below 6 pixels on the 1,000-pixel canvas.
Two different strings \emph{overlap} if their boxes share more than a quarter of the smaller box; identical strings stacked for a shadow or outline are ignored.
These three defects are severe and are added to those that the judge reports. For an edit, only strings that were not already affected in the input count.

\paragraph{Transparency.}
For requirements about transparency or unfilled geometry, the judge also receives a second rendering with a transparent page background, shown over a checkerboard. The white rendering is never used as evidence of transparency.

\subsection{Controlled probes and the \texorpdfstring{$L_1$}{L1} ablation}
\label{sec:supp:chain:probes}

The 40 probe targets come from 20 pairs of constructed submissions on ten development designs.
The two submissions of a pair differ in one controlled property, and each has a known label for one field.
\begin{itemize}
\item \emph{Near miss} (3 pairs): a canvas exactly 800 or 801 units wide for a requirement of exactly 800 by 500 (met versus unmet).
\item \emph{Composite} (3 pairs): the canvas check passes, and the circle that the same requirement asks for is present or absent (met versus unmet).
\item \emph{Qualitative color} (4 pairs): the same black circle, required to be ``black'' or ``exactly \#000000'' without a color measurement (met versus uncertain).
\item \emph{Transparency} (3 pairs): the same output with or without a measurement of its transparent pixels (met versus uncertain).
\item \emph{History} (4 pairs): in a two-step edit, a circle halved once or halved again, judged against the requirement that it has half its original diameter, with the original rendering as the historical reference (met versus unmet).
\item \emph{Preservation} (3 pairs): an edit that adds only the requested dot, or one that also moves a marker or changes a digit elsewhere (preserved versus changed).
\end{itemize}
Probes on one design share one constructed layout, so they form a diagnostic set rather than 40 independent samples.

To measure what $L_1$ contributes, we removed the measurement block from the judge input. The selected teacher then rejudged the 40 probes and the 98 development outputs used for teacher selection (\cref{sec:supp:human}).
The images, request, history, and requirements were kept, and $L_1$ failures were not applied.
The teacher then matches 28 of the 40 probe targets instead of all 40, as nine met targets and three unmet targets become \emph{uncertain}.
Of the 449 requirements with a determinate human reference label, the teacher matches 432 (96.2\%) with $L_1$ and 423 (94.2\%) without it, and nine correct judgments become wrong.
$L_1$ thus matters most for exact properties that a rendering shows poorly.

\subsection{Aggregation and confidence intervals}
\label{sec:supp:chain:aggregation}

Let $a_s\in\{0,1\}$ be the acceptance of a scored submission $s$, and let $S_\tau$ be the scored submissions of task $\tau$ (one for a single-request task, one per step for a sequence; excluded requests are left out).
Let $T_d$ be the tasks of design $d$ with at least one scored submission, and $D_f$ the designs of family $f$ with at least one such task.
The macro acceptance is
\begin{equation}
A=\frac{1}{6}\sum_{f}\frac{1}{|D_f|}\sum_{d\in D_f}\frac{1}{|T_d|}\sum_{\tau\in T_d}\frac{1}{|S_\tau|}\sum_{s\in S_\tau}a_s,
\end{equation}
and the score $A_c$ of a cell $c$ restricts $T_d$ to the tasks of that cell.
Each design has one task per cell, so $A$ equals the mean of the five $A_c$ when every task is scored.
For a 95\% interval, we resample the designs of each family with replacement while keeping the number of designs per family. We recompute the macro score for each of 2,000 resamples (seed~0) and take the 2.5th and 97.5th percentiles.
All tasks of a design stay together, so the interval reflects the dependence among tasks that share a design.

\subsection{Uncertain judgments}
\label{sec:supp:chain:uncertain}

Residual \emph{uncertain} judgments count as unmet (\cref{sec:measure:accept}).
Counting them as met at each decision, with the incoming ledger held fixed, would raise macro acceptance by 2.8 to 4.4\,pp for the frontier models.
It would change the order of only one pair, Claude Sonnet~5 and Claude Opus~4.6, which both round to 46.9\% in \cref{tab:main}. \Cref{tab:supp:exclusions} gives this upper bound for every method evaluated in all five cells.

\section{Judge prompts and teacher selection}
\label{sec:supp:teacher}

\subsection{Judge input and output}
\label{sec:supp:teacher:io}

Every judgment is a single chat request with a fixed system message (reproduced below).
The user message has three parts, in order.
The first is a JSON object with the task kind, the current request, the earlier requests of a sequence, the active requirements, the historical references they need, and the $L_1$ measurements (\cref{sec:supp:chain:l1}).
The second is the output template with the rules that apply to the request.
The third is the set of images, each preceded by its role: \texttt{output}, \texttt{before} for edits, \texttt{input} for Image2SVG, \texttt{history-before-request-$N$} for earlier states, and \texttt{output-transparency} when transparency is at stake.
A failed measurement is stated in words, with the observation first.
Model identity and provenance never enter the request.

The answer is a JSON object.
Each active requirement receives a label (\emph{met}, \emph{unmet}, or \emph{uncertain}), the image roles used as evidence, and a one-sentence reason.
A quality entry lists defect codes from the checklist and gives an appeal grade (\emph{poor}, \emph{adequate}, \emph{good}, or \emph{uncertain}).
For edits, a preservation entry lists each unintended change with severity \emph{minor} or \emph{major}.
An answer that breaks this schema is invalid.

\paragraph{Combining three passes.}
For main benchmark scoring, the teacher judges each request that reaches $L_2$ three times.
A requirement takes the label that at least two passes give, and \emph{uncertain} otherwise; the appeal grade follows the same rule.
A defect code counts if at least two passes list it, and a major unintended change counts if at least two passes report one.
A request is judged only when all three passes return a valid answer.

\paragraph{Prompt.}
The system prompt and the conditional rules are reproduced verbatim below.

\medskip

\promptstart{promptA}{System prompt\hfill{\mdseries every request}}
\promptitem{You judge standalone static SVG artwork. Use only the supplied task, active requirements and images. Do not infer model identity or require a particular DOM implementation.}
\promptitem{Evaluate every active requirement in requirements, including earlier requirements still in force, and evaluate visual quality separately. An object's presence does not establish its recognisability or a suitable layout.}
\promptitem{met means the entire requirement is satisfied. unmet means the images show it was not done, was done incorrectly, or was only partly done; almost or approximately satisfying it is still unmet unless the requirement itself permits approximation.}
\promptitem{Use uncertain only when the images cannot establish the property in principle (exact canvas dimensions, exact colour values, transparency or an unavailable original state), or the requirement itself is ambiguous.}
\promptitem{Qualitative colour words such as black, red or pale green are visual appearance requirements unless the request explicitly specifies an exact colour value. Do not require a numeric measurement or use uncertain merely because a qualitative colour has no exact-value evidence.}
\promptitem{A visible failure is unmet, not uncertain. Your own hesitation or insufficient inspection is not missing evidence. Conversely, do not assert met for properties the evidence cannot establish.}
\promptitem{Scaled screenshots on a white background cannot reliably prove exact canvas dimensions, exact colour values or transparency, including through visual proportional estimates. A visible violation is unmet; otherwise use uncertain. Do not guess source-code properties.}
\promptitem{If measurements supply an observed value for a requirement, use that observation for the measured clause: do not mark that clause uncertain or invent a different number.}
\promptitem{Judge visual quality separately from requirement satisfaction. defects lists defects actually visible in the output, using only the supplied checklist codes, or an empty array if none. label grades overall visual appeal: poor means defects impair understanding or use; adequate means usable with clear room for improvement; good means clear and coherent in the requested style with no obvious defects; uncertain means it cannot be judged.}
\promptitem{Without an image of the original state, do not infer original geometry from history text. Requirements needing that missing evidence are uncertain. Do not evaluate retired requirements.}
\promptitem{Return JSON only, without a reasoning trace. Give one brief English sentence stating observable evidence for each item; never invent measurements.}
\promptitem{Return exactly one entry for every active requirement, not just newly introduced goals.}
\promptitem{\pid{evidence\_images} must name the supplied image roles actually used. You may cite fewer than the template, but not an empty array unless label is uncertain and no relevant evidence is available; explain the missing evidence in reason.}
\promptitem{Each measurement covers only its own clause, such as canvas dimensions, NOT other clauses of the same requirement. A passing measurement does not establish the whole requirement as met: inspect the remaining clauses visually, and any failed clause makes the requirement unmet.}
\promptlast\promptitem{For a requirement with measurements, \pid{evidence\_images} must include ``measurement'' to acknowledge using them; cite image roles for its other clauses.}
\promptend

\promptstart{promptB}{Defect checklist\hfill{\mdseries every request}}
\promptlead{Quality defect checklist (defects may use only these codes):}
\promptitem{\pid{text\_clipped}=Text is clipped or extends outside the canvas and cannot be read in full;}
\promptitem{\pid{text\_overlap}=Text overlaps text or graphics and impairs reading;}
\promptitem{\pid{illegible\_text}=Text is too small or has too little contrast to read;}
\promptitem{\pid{occlusion}=Other elements obscure primary content;}
\promptitem{\pid{out\_of\_canvas}=Primary non-text content extends outside the canvas and is cut off;}
\promptitem{\pid{broken\_shape}=A shape is broken, incomplete or incorrectly joined and its intended form is unclear;}
\promptitem{\pid{text\_overflow}=Text extends beyond its containing box or shape but remains fully readable;}
\promptitem{\pid{misalignment}=Elements that should align or be evenly spaced are visibly misaligned;}
\promptitem{\pid{stray\_marks}=Extraneous marks or fragments are present;}
\promptitem{\pid{layout\_balance}=The layout is crowded, has excessive empty space or has unbalanced proportions;}
\promptlast\promptitem{\pid{style\_inconsistency}=Stroke widths, colours or drawing styles are inconsistent.}
\promptend

\promptstart{promptC}{History rule\hfill{\mdseries steps with historical references}}
\promptitem{\pid{history\_references} specifies the historical state needed for each active requirement. Image role \pid{history-before-request-N} is the actual state before request N, numbered from 1; before request 1 is the initial input.}
\promptitem{Compare the specified reference with output for these requirements, not only the latest before image. Apply a relative scale change once against the specified state, not again at each step. References come from the same actual trajectory and may already contain errors; they are not correct answers. If \pid{image\_role} is null with an unavailable explanation, that historical submission could not be rendered. Apply the uncertain rules to missing evidence; do not pretend to have seen it.}
\promptitem{Historical images supply evidence without reactivating retired requirements. Interpret preservation requirements subject to changes allowed by currently effective requests.}
\promptitem{A met judgment for a requirement with a historical reference must cite both its specified reference role and output. A visible counterexample or decisive measurement establishing unmet does not require unrelated historical citations.}
\promptlast\promptitem{preservation and edit defects still compare only this step's before and output. Do not count earlier errors as newly introduced. Adding historical images does not supply exact dimension, colour or transparency measurements.}
\promptend

\promptstart{promptD}{Transparency rule\hfill{\mdseries alpha-preserving rendering}}
\promptitem{Image role \pid{output-transparency} is the same output rendered with its alpha channel kept, shown over a white and grey checkerboard: fully transparent areas show the checkerboard, opaque areas hide it, and partly transparent areas let it show through. Use it, not the white-backed output, for transparency, opacity, translucency and unfilled clauses; it also separates painted white from transparent and a white fill from an empty interior. The checkerboard is a display aid, not part of the artwork: never treat it as content, background or a defect, and judge visual quality and other requirements from the white-backed output.}
\promptitem{An \pid{alpha\_canvas} measurement counts transparent, partly transparent and opaque pixels over the whole canvas. It states facts only: it does not say which pixels are the background or which object they belong to, and it decides no clause by itself.}
\promptlast\promptitem{A translucent object over an opaque area, or a clause whose region the images do not identify, may still not be established; then use uncertain. A compound requirement is met only if every clause is established; a visible violation of any clause is unmet.}
\promptend

\promptstart{promptE}{Edit rules\hfill{\mdseries edit requests}}
\promptitem{For edits, defects lists only defects newly introduced in this step, not defects already visible in before.}
\promptitem{For edits, preservation records only unintended changes newly introduced in this step, comparing the actual before image with output.}
\promptitem{First exclude changes requested by the current request and goals listed in requirements: these are not unintended changes regardless of their size, including requested changes to colour, dimensions or text.}
\promptitem{Then look for unrequested additions, losses, movements or deformations. List each in changes: what identifies where and what changed; severity=major means original content or usability was damaged (objects lost or replaced, text or data altered, substantial displacement, or overall palette or layout altered); minor means visible but not impairing understanding or use (slight displacement, slight colour difference or stroke-width change).}
\promptitem{label: preserved means no changes beyond those requested are visible and changes is empty; changed means at least one unintended change and changes is nonempty; uncertain means before and output do not permit a judgment and changes is empty.}
\promptlast\promptitem{Defects already present in before are not new changes. An unmet active requirement belongs under goals, not a second time under preservation.}
\promptend

\subsection{Teacher selection}
\label{sec:supp:teacher:selection}

\begin{table}[t]
\caption{\textbf{Teacher candidates} on the 98 development outputs used for teacher selection. We take the field-wise majority of three passes and report agreement with human reference labels (\%).
Req. covers 449 determinate requirements, and Appeal covers 98 visual-appeal grades.
Probes reports matches on controlled probe targets (\cref{sec:supp:chain:probes}).}
\label{tab:supp:teachers}
\centering
\small
\setlength{\tabcolsep}{8pt}
\begin{tabular}{@{}l ccc@{}}
\toprule
Candidate & Req. & Appeal & Probes \\
\midrule
GPT-6.1 Sol & \textbf{96.2} & \textbf{81.6} & \textbf{40/40} \\
GPT-6 Sol & 94.2 & 73.5 & \textbf{40/40} \\
Claude Opus 5.5 & 94.2 & 77.6 & 38/40 \\
Gemini 4 Argon & 93.1 & 68.4 & 38/40 \\
DeepSeek-V4.1-Flash & 88.6 & 71.4 & 37/40 \\
Grok 4.7 & 86.0 & 65.3 & 37/40 \\
Kimi K3 & 85.3 & 72.4 & 38/40 \\
\bottomrule
\end{tabular}
\end{table}

We compared seven candidates from six model families on 98 development outputs with 449 determinate human requirement labels (\cref{sec:supp:human}). All candidates received the same inputs and three passes each (\cref{tab:supp:teachers}).
For the candidate comparison, a label counts when two valid passes agree.
On the human reference labels for these 98 outputs (\cref{sec:supp:human}), GPT-6.1 Sol matches 432 of 449 requirement labels and 80 of 98 visual-appeal grades.
Its requirement agreement exceeds that of Claude Opus~5.5 and GPT-6 Sol by nine labels each. On the constructed probes, GPT-6.1 Sol and GPT-6 Sol both match all 40 targets.
The candidates also differ in the direction of their errors. Of the 234 requirements that the experts mark unmet, GPT-6.1 Sol marks 5 as met, whereas the other five families mark 15 to 61 as met.
Of the 215 that the experts mark met, it marks 7 as unmet, against 3 to 10 for the other families.

\paragraph{One pass versus three.}
On the 123 annotated outputs, the three individual passes match 94.4\%, 94.7\%, and 94.8\% of the 675 human requirement labels, and their majority vote matches 95.1\%.
Any two passes give the same label on 97.5--98.5\% of these requirements.
The vote thus removes a small amount of pass-to-pass variation, and the main benchmark scores use it.

\subsection{Appearance requirement of Image2SVG}
\label{sec:supp:teacher:appearance}

Image2SVG tasks are judged on \emph{objects}, \emph{text}, and \emph{appearance}; four test tasks combine the first two into a single \emph{content} requirement.
The appearance requirement reads:
\begin{quote}\small
The output reproduces the layout, proportions and main visual appearance of the input image: the main elements are in the same arrangement with similar relative positions and sizes, and the colour scheme and drawing style are the same. This requirement permits approximation. Small differences are allowed when they do not change what an element is, where it sits or whether its text is readable: for example thicker or thinner strokes and outlines or different corner rounding when every shape keeps its form, a different font face, weight or letter shapes, edge smoothness or anti-aliasing, and small shifts in position or size. It is unmet if a main element is missing, added or replaced, visible text is wrong or unreadable, or the arrangement, proportions, colours or drawing style are clearly different.
\end{quote}
We evaluated this wording on non-test data: 40 real outputs of non-test tasks, stratified by DINOv2 similarity, and eight constructed controls with known answers.
With this wording, the teacher answers all eight controls correctly. Its appearance judgments on the 40 real outputs match the aggregated ratings of three independent experts in every case.

\section{Student judges and human agreement}
\label{sec:supp:student}

\subsection{Evaluation sets}
\label{sec:supp:student:sets}

\Cref{tab:judge} reports agreement on three evaluation sets.
\emph{Agreement with the teacher} is measured on 316 development outputs with 1,312 requirement judgments. The 1,062 single-request labels include 29 \emph{uncertain} votes, for which agreement requires the same label. The 250 sequential labels are all determinate (\emph{met} or \emph{unmet}).
None of these outputs was used to train the students.
\emph{Agreement with humans} is measured on 123 outputs, including the 25 additional sequential steps annotated after teacher selection (\cref{sec:supp:human}). These outputs have 675 judged requirements (299 on single requests and 376 on sequential steps).
The \emph{controlled probes} are the 40 probe targets of \cref{sec:supp:chain}.
In every set, a missing or unparsable answer counts as a disagreement.

\subsection{Training and decoding}
\label{sec:supp:student:training}

\paragraph{Training data.}
Both students train on 1,583 teacher-labeled examples from training-split designs (\cref{tab:supp:student-training-data}).
Each training target is one complete teacher answer that matches the three-pass majority on every requirement.
Separately, 13 constructed pairs that differ in one measured property supervise selected fields.

\begin{table}[!ht]
\caption{\textbf{Training data for both student judges.} Sequential-edit outputs are counted per step.}
\label{tab:supp:student-training-data}
\centering
\footnotesize
\begin{tabular}{@{}lr@{}}
\toprule
SVG source & SFT examples \\
\midrule
Gemini 3.8 Flash & 364 \\
Gemini 4 Argon & 271 \\
Gemini 3.1 Pro & 111 \\
\addlinespace
Qwen3.8-27B & 341 \\
Qwen3-VL-8B & 238 \\
GLM-4.6V-Flash & 152 \\
InternVL3.5-14B & 43 \\
Qwen2.5-VL-7B & 18 \\
\midrule
All model outputs & 1,538 \\
Constructed examples & 45 \\
\midrule
Total & 1,583 \\
\bottomrule
\end{tabular}
\end{table}

\paragraph{Training.}
The two students start from the base checkpoints of Qwen3.5-4B and Qwen3.5-9B, respectively. Each trains a new LoRA adapter (rank 32, $\alpha=64$, dropout 0.05) for three epochs.
We use AdamW with a one-cycle schedule peaking at $10^{-4}$ after 10\% of the steps, an effective batch of 8 (micro-batch 1 with 8 accumulation steps), gradient clipping at 1, and seed~1.
The loss is the cross-entropy of the full teacher answer plus, with weight 1, the cross-entropy of the selected fields of the 13 pairs (25 fields).
Images are given at their native resolution, and each student trains on two RTX~4090 GPUs.

\paragraph{Decoding.}
The students decode greedily with seed~0 and at most 4,096 output tokens.
An answer that does not follow the output schema is sampled again at temperature 0.7 with seeds 1 to 4 until one parses; the untrained model is not resampled.
The teacher runs at temperature~0 with reasoning effort \emph{high} and a requested output budget of 4,096 tokens. Its three passes are combined field by field by majority vote (\cref{sec:supp:teacher}).

\subsection{Human agreement by task category}
\label{sec:supp:student:category}

\begin{table*}[t]
\caption{\textbf{Human agreement by task category}, on the 123 human-annotated outputs (agreement in \%, agreeing count in parentheses; $n$: outputs, Req.: judged requirements). Agreement uses the human reference labels (\cref{sec:supp:human}). Transparency requirements whose evidence cannot show transparency are excluded. Trained students resample invalid answers. A missing answer counts as disagreement.}
\label{tab:supp:human-by-category}
\centering
\small
\setlength{\tabcolsep}{6pt}
\begin{tabular}{@{}lrrcccc@{}}
\toprule
Task category & $n$ & Req. & Teacher & 4B student & 9B student & 4B untrained \\
\midrule
Text2SVG & 30 & 160 & 95.0 (152) & 91.9 (147) & 91.2 (146) & 55.6 (89) \\
Image2SVG & 30 & 86 & 98.8 (85) & 94.2 (81) & 94.2 (81) & 50.0 (43) \\
Single edit & 20 & 53 & 96.2 (51) & 88.7 (47) & 88.7 (47) & 69.8 (37) \\
Sequential steps & 43 & 376 & 94.1 (354) & 73.1 (275) & 79.5 (299) & 48.4 (182) \\
\midrule
All requirements & 123 & 675 & 95.1 (642) & 81.5 (550) & 84.9 (573) & 52.0 (351) \\
\bottomrule
\end{tabular}
\end{table*}

\Cref{tab:supp:human-by-category} breaks down the human-agreement rows of \cref{tab:judge} by task category.
On the three single-request categories, the 4B and 9B students are within eight percentage points of the teacher (88.7--94.2\% against 95.0--98.8\%).
The largest gap is on sequential steps. There, the 4B student agrees with the experts on 73.1\% of the requirements and the 9B student on 79.5\%, against 94.1\% for the teacher.
Without training, the 4B model reaches 52.0\% overall.

\paragraph{Routing.}
The deficit of the students is concentrated on sequential steps. A simple routing rule therefore recovers most of the teacher's agreement: it sends sequential steps to the teacher and everything else to the 4B student.
On the 123 annotated outputs, this rule sends 43 outputs to the teacher and agrees with the experts on 629 of 675 requirements (93.2\%), against 642 (95.1\%) when the teacher judges all outputs.
The scores in \cref{tab:main} do not use routing; all of them come from the three-pass teacher.

\paragraph{Request decisions.}
Acceptance combines several fields, so we also compare the final decisions.
We apply the acceptance rule of \cref{eq:accept} to the fields that the experts answered, identically for the experts and the teacher. A request is accepted if every annotated requirement is met, the edit has no major unintended change, and the output has no severe defect.
On a sequential step, this requires every annotated active requirement to be met.
Two outputs have an undetermined reference decision because a deciding requirement has no determinate label.
On the remaining 121 outputs, the reference accepts 25 and the teacher accepts 24.
The teacher matches the reference decision on 116 of 121 outputs (95.9\%, Cohen's $\kappa=0.87$), with two false acceptances and three false rejections.
By category, it agrees on 26 of 29 Text2SVG outputs, 29 of 30 Image2SVG outputs, all 19 single edits, and 42 of 43 sequential steps, including 24 of the 25 additional sequential steps.
On the 226 requirements from those 25 steps, the teacher matches 210 human reference labels, compared with 215 for Claude Opus~5.5 and 213 for Gemini~4 Argon.

\paragraph{Direction of teacher errors.}
On requirements, the errors of the teacher are balanced.
Of its 33 disagreements with the experts, it marks 10 requirements unmet that the experts mark met and 13 met that the experts mark unmet. It answers \emph{uncertain} on the other 10, which count as disagreements.

\paragraph{Compound edits.}
The 123 outputs in \cref{tab:judge} cover four task cells. For the fifth cell, we compare the teacher with human reference labels on 20 compound edits from the test split (\cref{sec:supp:human}).
The teacher matches the reference on 68 of 74 determinate requirements (91.9\%) and on 14 of 19 determinate request decisions (73.7\%, Cohen's $\kappa=0.43$).
Of the five differing decisions, the teacher accepts one output that the reference rejects and rejects four that the reference accepts.

\section{Human annotation protocol}
\label{sec:supp:human}

\paragraph{Annotators.}
Three experts with SVG design experience provided the human annotations.
Agreement in \cref{tab:judge} is measured against the human reference labels.
For each question, the human reference label is the answer that at least two of the three experts give. A requirement without such an answer, or whose majority answer is insufficient evidence, has an undetermined reference label.
Requirements with an undetermined human reference label are excluded from agreement counts.

\paragraph{Interface.}
Each annotator records individual ratings on a self-contained HTML page in a separate browser profile and exports the answers as JSON.
The page presents the request and the visual evidence, with the text translated into Chinese.
The evidence comprises the request, the earlier requests of a sequence, the active requirements, the rendered output, the input rendering for Image2SVG, the before rendering for edits, and the historical renderings that a requirement refers to.
The annotation pages use standard renderings, and we omit transparency judgments when these renderings provide insufficient evidence.
Translations preserve diagram labels, quantities, color codes, negations, and order, and we checked numbers and color codes against the English text.
The page hides the model, the teacher's labels, the judge scores, and the selection metadata, and it shows $L_1$ measurements as observations.
Annotators never need to read the SVG source.

\paragraph{Questions.}
For every active requirement, annotators answer \emph{met}, \emph{unmet}, or \emph{insufficient evidence}.
A requirement that is only partly done, or for which the output shows a counterexample, is unmet.
Insufficient evidence is reserved for evidence that is missing in principle or for an ambiguous requirement, and the annotator names the missing evidence.
For edits, annotators list the unintended changes that the step introduced, excluding requested changes, unmet goals, and problems already visible before the step. They rate each change as major (damaging content or usability) or minor.
They select severe and non-severe defects from the same checklist that the judge uses, and they grade overall visual appeal as poor, adequate, or good.
Historical requirements are judged against the historical rendering they refer to, not against the previous step.
As for the judge, a measurement decides only the clause it measures, and visual impression cannot overrule it.
Requirements whose answer an $L_1$ measurement already decides, such as a stated canvas size, are not asked and do not count as human answers.

\paragraph{Sample selection.}
We used 98 development outputs, annotated in two batches of 49, for teacher selection (\cref{sec:supp:teacher:selection}). These cover 30 Text2SVG outputs, 30 Image2SVG outputs, 20 single edits, and 18 steps drawn from nine sequential trajectories.

After selecting the teacher, we annotated a third batch of 25 additional sequential steps to assess agreement on sequential edits. It contains the 15 sequential steps of the development evaluation set (\cref{sec:supp:student:sets}) that had not yet been annotated and 10 late test steps with many carried requirements. The test steps came from ten source designs, with two per frontier model across five models. \Cref{tab:judge} reports human agreement on the 98 development outputs used for teacher selection and these 25 additional steps.

To assess agreement on compound edits, we also annotated 20 test outputs after selecting the teacher, with two outputs per frontier model and one per source design (\cref{sec:supp:student:category}). We sampled all outputs without consulting judge or human labels and excluded them from judge training.

\section{Full results and evaluation settings}
\label{sec:supp:results}

\subsection{Results by content family}
\label{sec:supp:results:family}

\begin{table}[t]
\caption{\textbf{Macro acceptance by content family} (\%): acceptance averaged over the source designs of each family as in \cref{tab:main}; the mean of the six columns is the Macro column of \cref{tab:main}. Bold: best baseline within each group.}
\label{tab:supp:family}
\centering
\footnotesize
\setlength{\tabcolsep}{2.4pt}
\begin{tabular}{@{}l cccccc@{}}
\toprule
Method & Icons & Illus. & Charts & Diagr. & Layouts & Slides \\
\midrule
GPT-5.6 Sol & \textbf{77.3} & \textbf{65.5} & \textbf{66.0} & 65.1 & \textbf{62.0} & 64.9 \\
Grok 4.6 & 58.8 & 59.5 & 64.0 & 57.7 & 61.3 & \textbf{65.5} \\
DeepSeek-V4.1-Flash & 61.2 & 48.1 & 62.2 & \textbf{66.8} & 61.9 & 62.6 \\
Gemini 3.8 Flash & 67.7 & 46.3 & 56.9 & 56.9 & 55.0 & 62.6 \\
Gemini 3.1 Pro & 63.1 & 50.0 & 52.8 & 53.5 & 56.1 & 59.8 \\
Qwen3.8-Flash & 59.7 & 46.0 & 50.1 & 58.2 & 47.7 & 51.8 \\
GPT-5.6 Terra & 63.2 & 41.5 & 61.8 & 54.5 & 45.1 & 47.3 \\
GLM-5.3-Flash & 49.5 & 42.7 & 47.6 & 56.7 & 46.0 & 58.5 \\
Claude Sonnet 5 & 44.8 & 37.4 & 51.7 & 49.6 & 45.9 & 51.9 \\
Claude Opus 4.6 & 47.4 & 41.5 & 50.0 & 48.0 & 40.6 & 53.8 \\
\midrule
Qwen3.8-27B + RL (ours) & 44.7 & 31.3 & 27.4 & 32.9 & 32.0 & 47.3 \\
Qwen3.8-27B & \textbf{38.8} & \textbf{31.0} & \textbf{28.4} & 28.5 & \textbf{30.2} & \textbf{44.2} \\
Gemma-4-31B-it & 30.3 & 21.6 & 25.5 & \textbf{29.0} & 28.2 & 30.4 \\
Mistral-Small-3.1-24B & 11.9 & 2.0 & 8.8 & 13.1 & 10.0 & 20.4 \\
Qwen3-VL-8B & 3.8 & 1.3 & 7.0 & 5.8 & 9.3 & 9.8 \\
GLM-4.6V-Flash & 3.8 & 1.0 & 2.0 & 3.3 & 2.8 & 3.2 \\
Qwen2.5-VL-7B & 1.1 & 0.0 & 2.3 & 2.2 & 2.2 & 1.7 \\
InternVL3.5-14B & 0.0 & 0.0 & 0.9 & 2.2 & 1.0 & 1.0 \\
\bottomrule
\end{tabular}
\end{table}

\Cref{tab:supp:family} splits the Macro column of \cref{tab:main} by content family.
For the frontier models, illustrations are the hardest family (37.4--65.5\%, mean 47.8\%) and icons the easiest (44.8--77.3\%, mean 59.3\%).
The other four families average between 52\% and 58\%.
No family is solved: the best cell of the table is 77.3\% (GPT-5.6 Sol on icons).
GPT-5.6 Sol is the best baseline in four of the six families, while DeepSeek-V4.1-Flash leads on diagrams and Grok~4.6 on slides.

\subsection{Exclusions and bounds}
\label{sec:supp:results:exclusions}

\begin{table*}[t]
\caption{\textbf{Scored requests and two bounds on macro acceptance} (\%, 1,200 test requests per method). Scored: requests that enter the denominators of \cref{tab:main}; excluded: requests without an outcome that can be scored (\cref{sec:supp:results:exclusions}). Lower bound: every excluded request counted as rejected. Upper bound: \emph{uncertain} counted as met with the incoming ledger held fixed; Requests gives the number of rejected requests this would accept.}
\label{tab:supp:exclusions}
\centering
\small
\setlength{\tabcolsep}{5pt}
\begin{tabular}{@{}l c cc c cc@{}}
\toprule
 & & \multicolumn{2}{c}{Test requests} & Lower & \multicolumn{2}{c}{\emph{Uncertain} as met} \\
\cmidrule(lr){3-4}\cmidrule(l){6-7}
Method & Macro & Scored & Excluded & bound & Requests & Upper bound \\
\midrule
GPT-5.6 Sol & 66.8 & 1,200 & 0 & 66.8 & 59 & 70.8 \\
Grok 4.6 & 61.1 & 1,198 & 2 & 61.1 & 59 & 65.4 \\
DeepSeek-V4.1-Flash & 60.5 & 1,192 & 8 & 60.3 & 62 & 64.8 \\
Gemini 3.8 Flash & 57.6 & 1,177 & 23 & 57.2 & 49 & 61.0 \\
Gemini 3.1 Pro & 55.9 & 1,173 & 27 & 55.5 & 60 & 60.0 \\
Qwen3.8-Flash & 52.3 & 1,176 & 24 & 52.0 & 58 & 56.5 \\
GPT-5.6 Terra & 52.2 & 1,196 & 4 & 52.2 & 50 & 55.1 \\
GLM-5.3-Flash & 50.2 & 1,186 & 14 & 50.0 & 50 & 54.4 \\
Claude Sonnet 5 & 46.9 & 1,189 & 11 & 46.8 & 47 & 49.7 \\
Claude Opus 4.6 & 46.9 & 1,182 & 18 & 46.7 & 49 & 50.0 \\
\midrule
Qwen3.8-27B + RL (ours) & 35.9 & 1,191 & 9 & 35.9 & 32 & 38.6 \\
Qwen3.8-27B & 33.5 & 1,190 & 10 & 33.5 & 35 & 36.1 \\
Gemma-4-31B-it & 27.5 & 1,194 & 6 & 27.5 & 46 & 30.4 \\
Mistral-Small-3.1-24B & 11.0 & 1,189 & 11 & 11.0 & 17 & 11.8 \\
Qwen3-VL-8B & 6.2 & 1,192 & 8 & 6.2 & 7 & 6.6 \\
GLM-4.6V-Flash & 2.7 & 1,177 & 23 & 2.7 & 2 & 3.0 \\
Qwen2.5-VL-7B & 1.6 & 1,143 & 57 & 1.5 & 2 & 1.6 \\
InternVL3.5-14B & 0.8 & 1,193 & 7 & 0.8 & 0 & 0.8 \\
\bottomrule
\end{tabular}
\end{table*}

For each method evaluated in all five cells, \cref{tab:supp:exclusions} lists how many of the 1,200 test requests are scored and how many are excluded from the denominators (\cref{sec:measure:accept}).
A request is excluded when it has no outcome that the measurement chain can score.
Most exclusions follow from an invalid sequential output, which itself counts as rejected.
The next step then has no previous rendering against which to judge changes, and for the step after that, the states of the carried requirements are unknown.
Scoring resumes once both the previous rendering and the incoming requirement states are available. The remaining exclusions are requests without a model answer.
Frontier models lose between 0 and 27 of their 1,200 requests. The largest count overall is 57, for Qwen2.5-VL-7B, whose sequential outputs are often invalid.

Counting every excluded request as rejected lowers macro acceptance by at most 0.40\,pp (Gemini~3.8 Flash).
The order of the methods is unchanged except for one nearly tied pair in \cref{tab:main}: Qwen3.8-Flash (52.3\%) and GPT-5.6 Terra (52.2\%) swap places.
The opposite bound counts \emph{uncertain} labels as met. \Cref{sec:supp:chain:uncertain} discusses it for the frontier models; for the open-weight models, it adds at most 2.9\,pp.

\subsection{Inference settings}
\label{sec:supp:results:settings}

Each request is scored on one submission, with no selection among candidates.

\paragraph{Frontier models.}
The ten frontier models are queried through the chat APIs of their providers with streaming, temperature~0, seed~0, and reasoning effort \emph{high}.
The base output budget is 49,152 tokens per response, and edits receive more for long sources (\cref{sec:supp:construct:budget}).

\paragraph{Open-weight models.}
The seven open-weight VLMs and our trained model are served with vLLM~0.19.1 in BF16 (Mistral-Small-3.1-24B in its released FP8 format) on four RTX~4090 GPUs.
They use a default context window of 131,072 tokens, temperature~0, and seed~0.
InternVL3.5-14B reaches this window through YaRN RoPE scaling with factor~4 over its native 32,768 positions.
Chat templates are used as released, except that thinking is disabled for Qwen3.8-27B (with and without RL) and GLM-4.6V-Flash.
The base output budget is 24,576 tokens per response and is extended for long sources in the same way.

\paragraph{Specialized systems.}
StarVector-8B, in its image-to-SVG checkpoint, uses its released generation settings: nucleus sampling with $p=0.9$ and temperature~1.5, two beams, repetition penalty~3.1, and at most 4,000 positions including the image embedding.
OmniSVG-1.1-8B uses its released sampling defaults for each task type, 448-pixel input images, and at most 1,536 new tokens.
VTracer~0.6.15 runs deterministically in color spline mode with stacked layers, speckle filter~4, color precision~6, layer difference~16, corner threshold~60\textdegree, length threshold~4, splice threshold~45\textdegree, and path precision~8.
None of the three receives a revision, filtering, or repair step.

\subsection{Sequential editing by step}
\label{sec:supp:results:sequential}

\begin{table*}[t]
\caption{\textbf{Sequential editing by step} (test split, 120 trajectories per method; \%). Acceptance at step $k$: share of scored step-$k$ requests that are accepted; $^\ast$only the 12 seven-step trajectories have a step~7. All steps: share of all trajectories accepted at every one of their steps, where an invalid step fails its trajectory; the solid lines in \cref{fig:sequential}(a) give this share at each step among the trajectories that reach it. Rejected: number of rejected steps; the last five columns assign each to the first condition of \cref{eq:accept} that it fails (\cref{fig:sequential}(b)). Methods as in \cref{fig:sequential}.}
\label{tab:supp:sequential}
\centering
\small
\setlength{\tabcolsep}{3.4pt}
\begin{tabular}{@{}l *{7}{c} c c *{5}{c}@{}}
\toprule
 & \multicolumn{7}{c}{Acceptance at step} & All & & \multicolumn{5}{c}{First failed condition of rejected steps} \\
\cmidrule(lr){2-8}\cmidrule(l){11-15}
Method & 1 & 2 & 3 & 4 & 5 & 6 & 7$^\ast$ & steps & Rejected & Invalid & Goal & Regress. & Major & Severe \\
\midrule
GPT-5.6 Sol & 70.0 & 68.3 & 79.2 & 85.7 & 80.2 & 83.2 & 75.0 & 27.5 & 161 & 0.6 & 62.1 & 19.9 & 3.7 & 13.7 \\
Grok 4.6 & 76.7 & 73.1 & 78.2 & 79.0 & 74.1 & 77.9 & 75.0 & 28.3 & 169 & 4.1 & 61.5 & 20.1 & 2.4 & 11.8 \\
DeepSeek-V4.1-Flash & 73.3 & 62.4 & 74.1 & 79.7 & 75.9 & 76.1 & 75.0 & 25.0 & 188 & 5.9 & 63.3 & 13.3 & 2.1 & 15.4 \\
Gemini 3.8 Flash & 70.8 & 63.0 & 71.1 & 76.6 & 68.8 & 67.6 & 81.8 & 20.0 & 211 & 11.4 & 52.1 & 19.0 & 4.7 & 12.8 \\
Gemini 3.1 Pro & 69.2 & 64.3 & 67.6 & 72.6 & 71.4 & 65.5 & 83.3 & 15.8 & 217 & 10.6 & 57.6 & 15.7 & 4.1 & 12.0 \\
Qwen3.8-Flash & 63.3 & 53.8 & 58.8 & 66.7 & 71.8 & 68.2 & 75.0 & 15.0 & 252 & 9.9 & 59.5 & 14.7 & 3.6 & 12.3 \\
GPT-5.6 Terra & 54.2 & 61.3 & 76.3 & 76.3 & 75.0 & 70.8 & 66.7 & 11.7 & 223 & 2.2 & 54.3 & 24.7 & 4.9 & 13.9 \\
GLM-5.3-Flash & 65.0 & 51.3 & 56.9 & 68.1 & 64.0 & 62.2 & 66.7 & 11.7 & 273 & 16.5 & 61.2 & 11.4 & 0.7 & 10.3 \\
Claude Sonnet 5 & 64.2 & 48.7 & 62.7 & 73.9 & 64.9 & 64.6 & 66.7 & 13.3 & 261 & 9.6 & 65.5 & 13.0 & 1.9 & 10.0 \\
Claude Opus 4.6 & 67.5 & 56.1 & 64.9 & 72.4 & 73.7 & 67.9 & 66.7 & 17.5 & 231 & 9.1 & 68.0 & 11.7 & 2.2 & 9.1 \\
\midrule
Qwen3.8-27B + RL (ours) & 53.3 & 49.2 & 47.1 & 38.5 & 34.2 & 19.8 & 25.0 & 2.5 & 424 & 53.1 & 38.9 & 4.2 & 0.5 & 3.3 \\
Qwen3.8-27B & 48.3 & 44.4 & 48.3 & 37.6 & 32.5 & 17.9 & 33.3 & 1.7 & 438 & 48.2 & 41.6 & 6.2 & 0.2 & 3.9 \\
Mistral-Small-3.1-24B & 13.3 & 14.7 & 14.8 & 30.5 & 23.3 & 17.9 & 8.3 & 0.0 & 575 & 23.1 & 69.7 & 4.5 & 0.9 & 1.7 \\
Qwen3-VL-8B & 5.8 & 5.9 & 6.7 & 11.0 & 7.9 & 10.0 & 0.0 & 0.0 & 657 & 42.2 & 54.5 & 1.7 & 0.9 & 0.8 \\
\bottomrule
\end{tabular}
\end{table*}

\Cref{tab:supp:sequential} gives the numbers behind \cref{fig:sequential}.
For the frontier models, per-step acceptance ranges from 49\% to 86\%. The second step has the lowest acceptance for nine of the ten models, and later steps are often easier.
Over the first six steps, trajectory acceptance nevertheless falls step by step, because each step can fail the trajectory.
The open-weight models behave differently.
For Qwen3.8-27B, with and without RL, per-step acceptance falls from about 50\% at the first step to about 20\% at the sixth. Invalid outputs are the most common reason for rejection (48--53\% of rejected steps).

\paragraph{Checking only the current request.}
\Cref{tab:supp:cgo} isolates the requirement ledger.
It rescores the same sequential outputs, with the same labels and no new judge call, under a rule that drops the carried requirements. Under this rule, a step is accepted if it is valid, meets every current goal, and has no major change or severe defect.
For every frontier model, per-step acceptance rises by 2.4 to 4.3\,pp. The number of trajectories accepted at every step rises for nine of the ten models, and Claude Opus~4.6 stays at 21 of 120.
The best trajectory rate rises from 28.3\% to 33.3\% (Grok~4.6, 34 to 40 trajectories).
The rise is not uniform across models.
GPT-5.6 Terra has the largest share of rejections first attributed to a regression (24.7\%, \cref{tab:supp:sequential}). It also gains the most per step (4.3\,pp), and its accepted trajectories rise from 14 to 19.
It thereby moves ahead of Gemini~3.8 Flash in per-step acceptance and ahead of Claude Sonnet~5 in trajectory acceptance.
An evaluation without the ledger would therefore both overstate how well models keep earlier requirements and change their order.

\begin{table}[t]
\caption{\textbf{Checking only the current request} (sequential editing, test split). The same labels are scored under \cref{eq:accept} (Ledger) and under a rule that ignores carried requirements (Current): a step is accepted if it is valid, meets every current goal, and has no major change or severe defect. Per-step acceptance pools all scored steps of a method ($\Delta$ in pp); Trajectories: number of the 120 trajectories accepted at every step. The Ledger counts match the All-steps column of \cref{tab:supp:sequential}.}
\label{tab:supp:cgo}
\centering
\small
\setlength{\tabcolsep}{1.5pt}
\begin{tabular}{@{}l ccc cc@{}}
\toprule
 & \multicolumn{3}{c}{Per-step (\%)} & \multicolumn{2}{c}{Trajectories} \\
\cmidrule(lr){2-4}\cmidrule(l){5-6}
Method & Ledger & Current & $\Delta$ & Ledger & Current \\
\midrule
GPT-5.6 Sol & 77.6 & 80.7 & $+3.1$ & 33 & 38 \\
Grok 4.6 & 76.5 & 79.5 & $+3.1$ & 34 & 40 \\
DeepSeek-V4.1-Flash & 73.6 & 76.0 & $+2.4$ & 30 & 31 \\
Gemini 3.8 Flash & 69.8 & 73.1 & $+3.3$ & 24 & 26 \\
Gemini 3.1 Pro & 68.7 & 71.4 & $+2.7$ & 19 & 21 \\
Qwen3.8-Flash & 63.8 & 67.0 & $+3.2$ & 18 & 20 \\
GPT-5.6 Terra & 68.9 & 73.2 & $+4.3$ & 14 & 19 \\
GLM-5.3-Flash & 61.3 & 63.9 & $+2.5$ & 14 & 16 \\
Claude Sonnet 5 & 63.2 & 66.6 & $+3.4$ & 16 & 17 \\
Claude Opus 4.6 & 67.1 & 69.7 & $+2.6$ & 21 & 21 \\
\midrule
Qwen3.8-27B + RL (ours) & 40.4 & 42.2 & $+1.8$ & 3 & 3 \\
Qwen3.8-27B & 38.3 & 41.1 & $+2.8$ & 2 & 5 \\
Mistral-Small-3.1-24B & 18.9 & 21.0 & $+2.1$ & 0 & 0 \\
Qwen3-VL-8B & 7.7 & 8.7 & $+1.0$ & 0 & 1 \\
\bottomrule
\end{tabular}
\end{table}

\subsection{Image similarity and acceptance}
\label{sec:supp:results:similarity}

\begin{table}[t]
\caption{\textbf{Image similarity against acceptance} (Image2SVG, test split). $n$: valid reconstructions with a similarity score and a teacher decision; Acc.: share of them accepted (\%). Similarities compare the rendering of the reconstruction with the source rendering. AUROC: probability that an accepted reconstruction is more similar to the source than a rejected one.}
\label{tab:supp:similarity}
\centering
\small
\setlength{\tabcolsep}{1.6pt}
\begin{tabular}{@{}l c c cc cc@{}}
\toprule
 & & & \multicolumn{2}{c}{Mean} & \multicolumn{2}{c}{AUROC} \\
\cmidrule(lr){4-5}\cmidrule(l){6-7}
Method & $n$ & Acc. & DINOv2 & SSIM & DINOv2 & SSIM \\
\midrule
GPT-5.6 Sol & 120 & 54.2 & 0.987 & 0.896 & 0.70 & 0.70 \\
GPT-5.6 Terra & 120 & 43.3 & 0.981 & 0.892 & 0.76 & 0.79 \\
Gemini 3.1 Pro & 117 & 16.2 & 0.946 & 0.766 & 0.84 & 0.85 \\
DeepSeek-V4.1-Flash & 120 & 21.7 & 0.935 & 0.710 & 0.83 & 0.70 \\
Qwen3.8-Flash & 117 & 27.4 & 0.949 & 0.717 & 0.84 & 0.73 \\
GLM-5.3-Flash & 118 & 13.6 & 0.915 & 0.689 & 0.89 & 0.82 \\
\midrule
Pooled & 712 & 29.5 & 0.952 & 0.779 & 0.83 & 0.79 \\
\bottomrule
\end{tabular}
\end{table}

For Image2SVG, we compare each valid reconstruction with the source rendering that the model received.
DINOv2 similarity is the cosine between the CLS embeddings of DINOv2-base~\cite{oquab2024dinov2}, with each image resized to 518 pixels on its longer side.
SSIM~\cite{wang2004ssim} is computed on RGB images composited onto white at 512 pixels on the longer side.
The source is letterboxed into the frame of the rendering in the same way as the renderer fits an SVG, so a reconstruction with the wrong aspect ratio is penalized.
Neither measure enters acceptance.
We analyze the six frontier models with similarity scores; the mean SSIM of VTracer is 0.962.

Similarity roughly orders reconstructions by acceptance (\cref{tab:supp:similarity}). The pooled area under the receiver operating characteristic curve (AUROC) is 0.83 for DINOv2 and 0.79 for SSIM, but similarity cannot replace requirement checks.
Pooled over the six models, 39.5\% of the 205 reconstructions with a DINOv2 similarity of at least 0.99 are rejected, as are 60.9\% of the 535 with a similarity of at least 0.95.
By DINOv2 quartile, acceptance rises from 0.6\% in the least similar quarter to 17.4\%, 39.3\%, and 60.7\% in the most similar quarter.
GPT-5.6 Sol has the reconstructions most similar to their sources (mean DINOv2 0.987). Within this model, similarity separates accepted from rejected reconstructions less well: the AUROC is 0.70 for both measures, against 0.83 and 0.79 when the six models are pooled.

\section{Revision experiment}
\label{sec:supp:revision}

This section gives the protocol and the complete results behind \cref{sec:results:revision} and \cref{fig:revision}.

\begin{table*}[t]
\caption{\textbf{Revision results for all models, conditions, and depths.} Acc.: acceptance in \% of the submission after the given number of revision rounds. $\Delta$: paired change in percentage points against the shared first draft, on the tasks scorable at both endpoints, with 95\% source-design bootstrap CIs; $^{*}$ marks intervals that exclude zero. B/R: number of accepted first drafts that the revision broke / rejected first drafts that it repaired. Every cell has 72 paired tasks.}
\label{tab:supp:revision}
\centering
\footnotesize
\setlength{\tabcolsep}{2.6pt}
\begin{tabular}{@{}ll c ccc ccc ccc@{}}
\toprule
 & & First & \multicolumn{3}{c}{One round} & \multicolumn{3}{c}{Two rounds} & \multicolumn{3}{c}{Four rounds} \\
\cmidrule(lr){4-6}\cmidrule(lr){7-9}\cmidrule(l){10-12}
Model & Feedback & draft & Acc. & $\Delta$ [95\% CI] & B/R & Acc. & $\Delta$ [95\% CI] & B/R & Acc. & $\Delta$ [95\% CI] & B/R \\
\midrule
GPT-5.6 Sol & blind & 61.1 & 54.2 & ${-}6.9$ {\scriptsize[${-}18.1$, ${+}2.8$]}\phantom{$^{*}$} & 11/6 & 54.2 & ${-}6.9$ {\scriptsize[${-}16.7$, ${+}2.8$]}\phantom{$^{*}$} & 10/5 & 45.8 & ${-}15.3$ {\scriptsize[${-}26.4$, ${-}4.2$]}$^{*}$ & 17/6 \\
 & public & 61.1 & 54.2 & ${-}6.9$ {\scriptsize[${-}16.7$, ${+}2.8$]}\phantom{$^{*}$} & 10/5 & 44.4 & ${-}16.7$ {\scriptsize[${-}26.4$, ${-}6.9$]}$^{*}$ & 15/3 & 44.4 & ${-}16.7$ {\scriptsize[${-}27.8$, ${-}4.2$]}$^{*}$ & 18/6 \\
\addlinespace[2pt]
Grok 4.6 & blind & 56.9 & 40.3 & ${-}16.7$ {\scriptsize[${-}26.4$, ${-}6.9$]}$^{*}$ & 13/1 & 30.6 & ${-}26.4$ {\scriptsize[${-}37.5$, ${-}15.3$]}$^{*}$ & 21/2 & 30.6 & ${-}26.4$ {\scriptsize[${-}37.5$, ${-}15.3$]}$^{*}$ & 21/2 \\
 & public & 56.9 & 38.9 & ${-}18.1$ {\scriptsize[${-}27.8$, ${-}8.3$]}$^{*}$ & 15/2 & 27.8 & ${-}29.2$ {\scriptsize[${-}40.3$, ${-}18.1$]}$^{*}$ & 23/2 & 20.8 & ${-}36.1$ {\scriptsize[${-}47.2$, ${-}25.0$]}$^{*}$ & 26/0 \\
\addlinespace[2pt]
Gemini 3.8 Flash & blind & 61.1 & 47.2 & ${-}13.9$ {\scriptsize[${-}25.0$, ${-}2.8$]}$^{*}$ & 14/4 & 44.4 & ${-}16.7$ {\scriptsize[${-}27.8$, ${-}5.6$]}$^{*}$ & 16/4 & 45.8 & ${-}15.3$ {\scriptsize[${-}26.4$, ${-}4.2$]}$^{*}$ & 15/4 \\
 & public & 61.1 & 48.6 & ${-}12.5$ {\scriptsize[${-}23.6$, ${-}1.4$]}$^{*}$ & 14/5 & 45.8 & ${-}15.3$ {\scriptsize[${-}27.8$, ${-}2.8$]}$^{*}$ & 18/7 & 51.4 & ${-}9.7$ {\scriptsize[${-}23.6$, ${+}4.2$]}\phantom{$^{*}$} & 18/11 \\
\addlinespace[2pt]
DeepSeek-V4.1-Flash & blind & 58.3 & 55.6 & ${-}2.8$ {\scriptsize[${-}12.5$, ${+}6.9$]}\phantom{$^{*}$} & 9/7 & 50.0 & ${-}8.3$ {\scriptsize[${-}18.1$, ${+}2.8$]}\phantom{$^{*}$} & 11/5 & 43.1 & ${-}15.3$ {\scriptsize[${-}26.4$, ${-}2.8$]}$^{*}$ & 16/5 \\
 & public & 58.3 & 51.4 & ${-}6.9$ {\scriptsize[${-}15.3$, ${+}1.4$]}\phantom{$^{*}$} & 9/4 & 43.1 & ${-}15.3$ {\scriptsize[${-}25.0$, ${-}5.6$]}$^{*}$ & 13/2 & 47.2 & ${-}11.1$ {\scriptsize[${-}22.2$, ${-}1.4$]}$^{*}$ & 12/4 \\
\addlinespace[2pt]
Claude Sonnet 5 & blind & 43.1 & 33.3 & ${-}9.7$ {\scriptsize[${-}20.8$, ${+}1.4$]}\phantom{$^{*}$} & 13/6 & 31.9 & ${-}11.1$ {\scriptsize[${-}22.2$, ${+}1.4$]}\phantom{$^{*}$} & 15/7 & 25.0 & ${-}18.1$ {\scriptsize[${-}29.2$, ${-}6.9$]}$^{*}$ & 17/4 \\
 & public & 43.1 & 38.9 & ${-}4.2$ {\scriptsize[${-}13.9$, ${+}5.6$]}\phantom{$^{*}$} & 9/6 & 27.8 & ${-}15.3$ {\scriptsize[${-}25.0$, ${-}5.6$]}$^{*}$ & 13/2 & 22.2 & ${-}20.8$ {\scriptsize[${-}31.9$, ${-}9.7$]}$^{*}$ & 18/3 \\
\addlinespace[2pt]
Qwen3.8-27B & blind & 29.2 & 23.6 & ${-}5.6$ {\scriptsize[${-}12.5$, ${+}1.4$]}\phantom{$^{*}$} & 7/3 & 18.1 & ${-}11.1$ {\scriptsize[${-}18.1$, ${-}4.2$]}$^{*}$ & 9/1 & 12.5 & ${-}16.7$ {\scriptsize[${-}26.4$, ${-}8.3$]}$^{*}$ & 14/2 \\
 & public & 29.2 & 29.2 & $0.0$ {\scriptsize[${-}6.9$, ${+}6.9$]}\phantom{$^{*}$} & 4/4 & 12.5 & ${-}16.7$ {\scriptsize[${-}26.4$, ${-}8.3$]}$^{*}$ & 14/2 & 4.2 & ${-}25.0$ {\scriptsize[${-}34.7$, ${-}15.3$]}$^{*}$ & 19/1 \\
\bottomrule
\end{tabular}
\end{table*}

\begin{table}[t]
\caption{\textbf{Public feedback minus blind revision}, paired difference in acceptance (pp) at equal depth, with 95\% source-design bootstrap CIs below each value; $^{*}$ marks intervals that exclude zero. Every comparison has 72 paired tasks.}
\label{tab:supp:revision-feedback}
\centering
\footnotesize
\setlength{\tabcolsep}{3pt}
\begin{tabular}{@{}l ccc@{}}
\toprule
Model & One round & Two rounds & Four rounds \\
\midrule
GPT-5.6 Sol & $0.0$ & ${-}9.7$\rlap{$^{*}$} & ${-}1.4$ \\
 & {\scriptsize[${-}9.7$, ${+}9.7$]} & {\scriptsize[${-}16.7$, ${-}2.8$]} & {\scriptsize[${-}12.5$, ${+}8.3$]} \\
Grok 4.6 & ${-}1.4$ & ${-}2.8$ & ${-}9.7$\rlap{$^{*}$} \\
 & {\scriptsize[${-}8.3$, ${+}6.9$]} & {\scriptsize[${-}11.1$, ${+}5.6$]} & {\scriptsize[${-}16.7$, ${-}2.8$]} \\
Gemini 3.8 Flash & ${+}1.4$ & ${+}1.4$ & ${+}5.6$ \\
 & {\scriptsize[${-}5.6$, ${+}8.3$]} & {\scriptsize[${-}8.3$, ${+}11.1$]} & {\scriptsize[${-}5.6$, ${+}16.7$]} \\
DeepSeek-V4.1-Flash & ${-}4.2$ & ${-}6.9$ & ${+}4.2$ \\
 & {\scriptsize[${-}12.5$, ${+}4.2$]} & {\scriptsize[${-}16.7$, ${+}2.8$]} & {\scriptsize[${-}6.9$, ${+}15.3$]} \\
Claude Sonnet 5 & ${+}5.6$ & ${-}4.2$ & ${-}2.8$ \\
 & {\scriptsize[${-}5.6$, ${+}16.7$]} & {\scriptsize[${-}16.7$, ${+}8.3$]} & {\scriptsize[${-}15.3$, ${+}8.3$]} \\
Qwen3.8-27B & ${+}5.6$ & ${-}5.6$ & ${-}8.3$\rlap{$^{*}$} \\
 & {\scriptsize[${-}1.4$, ${+}12.5$]} & {\scriptsize[${-}12.5$, ${+}1.4$]} & {\scriptsize[${-}15.3$, ${-}1.4$]} \\
\bottomrule
\end{tabular}
\end{table}

\paragraph{Tasks and models.}
The experiment uses 72 test tasks from 72 distinct source designs: three tasks for each combination of the six content families and the four single-request cells (Text2SVG, Image2SVG, single edit, compound edit).
The tasks were drawn by a seeded shuffle within these 24 strata, from task metadata alone and before any revision output was scored.
The same 72 tasks are used for all six models.
We exclude sequential tasks because the experiment isolates repeated attempts at one fixed request, whereas sequential editing issues a new request at every step.
The six models are GPT-5.6 Sol, Grok~4.6, Gemini~3.8 Flash, DeepSeek-V4.1-Flash, Claude Sonnet~5, and Qwen3.8-27B, with the decoding settings and output budgets of the main evaluation (\cref{sec:supp:results:settings}).

\paragraph{Protocol.}
The first draft of a model is its submission from the main evaluation (\cref{tab:main}), and both feedback conditions start from that same SVG.
The revision experiment scores the first drafts separately alongside their revisions, so a first-draft decision can differ from its main-evaluation decision.
From this draft, each condition runs one trajectory of four revision rounds.
The conversation keeps the original request with its goals and input image, all revision messages so far, and the latest SVG of the model.
As in sequential editing, the code of earlier drafts and of the source SVG is replaced by a placeholder once a newer draft exists.
In the \emph{blind} condition, each revision message is the single sentence ``Revise your SVG for the same request.''
In the \emph{public-feedback} condition, the same sentence is followed by what a user could obtain without a judge.
This feedback comprises the rendering of the latest draft when it renders, the diagnostic of the static-vector gate (whether the answer parses, has an \texttt{<svg>} root, and stays within the output contract), and the outcome of the canvas checks that a program can decide.
The message states that these checks settle none of the requirements as a whole and that content, preservation, and visual quality are unassessed.
No judge label, requirement state, defect flag, or acceptance decision is ever shown to the model.
The experiment thus measures revision as a user without a judge can drive it. Feedback that names the unmet requirements would need the judge at test time and is not tested here.
Before the test tasks were run, both conditions were exercised on 24 development tasks to calibrate token usage and context capacity.

\paragraph{Scoring.}
We score the submission after one, two, and four rounds with the measurement chain of \cref{sec:measure}; the third-round output is kept but not scored.
A revised edit is compared with the original source SVG, exactly as the first draft is.
An invalid revision counts as rejected, and we never fall back to an earlier valid draft.
Acceptance is averaged as in \cref{sec:measure:accept}.
Because every source design contributes one task, the bootstrap over source designs is a bootstrap over tasks.
Changes against the first draft, and differences between the two conditions, are paired: they use only the tasks that are scorable at both endpoints.
All six models have all 72 tasks at every endpoint, so every paired comparison uses 72 tasks.

\paragraph{Results.}
\Cref{tab:supp:revision} lists every model, condition, and depth.
After four blind rounds, the paired change is negative for all six models (from $-15.3$ to $-26.4$\,pp), and all six intervals exclude zero.
After a single blind round, the intervals of GPT-5.6 Sol, DeepSeek-V4.1-Flash, Claude Sonnet~5, and Qwen3.8-27B still include zero, so we claim the decline only for four rounds.
In every one of the 36 cells, revision breaks at least as many accepted first drafts as it repairs rejected ones. The two counts are equal only for Qwen3.8-27B after one round of public feedback.
With public feedback, the four-round change is negative for all six models, and its interval excludes zero for five of them. The exception is Gemini~3.8 Flash ($-9.7$\,pp, $[-23.6, +4.2]$).
\Cref{tab:supp:revision-feedback} compares the two conditions at equal depth. Of the 18 paired differences, 3 exclude zero, and all three are negative (GPT-5.6 Sol after two rounds, Grok~4.6 and Qwen3.8-27B after four).
For these six models and 72 tasks, no paired comparison shows a statistically detectable gain from public feedback over blind revision.
For Qwen3.8-27B, four rounds of public feedback leave 3 of 72 tasks accepted, down from 21.

\section{Training details}
\label{sec:supp:training}

\paragraph{Training pool and audit-driven adjustment.}
The initial pool contains 606 edit tasks from 166 non-test source designs.
The pool uses openly licensed designs disjoint from the benchmark. Of its edits, 346 are constructed programmatically with instructions rephrased by Qwen3-32B. The other 260 are written by Gemini 4 Argon and Gemini 3.8 Flash, and GPT-6 Sol verified their reference solutions goal by goal.
At step 25, the positional judgments of the reward judge were least reliable on tasks requiring centering or mirroring about a center line.
We removed every task whose instruction or goals mention a center or the middle, which covers these tasks, and continued training on the remaining 362.

\paragraph{Reward and objective.}
Policy $\pi_\theta$ samples $K=8$ outputs $y_1,\dots,y_K$ per task $x$ at temperature 1 (at most 24,576 tokens each), scored by $R(x,y_k)$ in \cref{eq:reward}.
A goal counts as met at a judge probability of ${\geq}\,0.3$ in $R_{\text{req}}$ and ${\geq}\,0.9$ in $R_{\text{acc}}$, read from the answer of the judge.
At the first token of each goal label, we take the probability of \emph{met} among the top-5 alternatives and normalize it over the three labels. Where this probability cannot be read, the answered label is kept.
Rewards are centered within each group but not divided by the standard deviation of the group,
\begin{equation}
\hat{A}_k = R(x,y_k) - \frac{1}{K}\sum_{j=1}^{K} R(x,y_j),
\end{equation}
and we maximize the clipped GRPO objective~\cite{deepseekmath2024} without a KL penalty,
\begin{equation}
\begin{aligned}
\mathcal{J}(\theta)&=\mathbb{E}\left[\frac{1}{K}\sum_{k=1}^{K}\frac{1}{|y_k|}\sum_{\ell=1}^{|y_k|} g_{k\ell}\right],\\
g_{k\ell}&=\min\big(\rho_{k\ell}\hat{A}_k,\ \operatorname{clip}(\rho_{k\ell},1{-}\epsilon,1{+}\epsilon)\,\hat{A}_k\big),
\end{aligned}
\end{equation}
where $\rho_{k\ell}=\pi_\theta(y_{k\ell}\mid x,y_{k,<\ell})/\pi_{\theta_{\text{old}}}(y_{k\ell}\mid x,y_{k,<\ell})$ and $\epsilon=0.2$.
Here $y_{k\ell}$ is token $\ell$, $|y_k|$ is the output length, and $\theta_{\text{old}}$ are the rollout parameters; the expectation is over tasks and rollouts.
Each step samples four tasks and uses the resulting 32 outputs for a single update.
We train LoRA~\cite{lora2021} adapters of rank 64 ($\alpha=128$) on all linear layers of the language model with a learning rate of $10^{-5}$.

\paragraph{Reward judge.}
The reward judge is the 4B student of \cref{sec:supp:student:training}, retrained from the base checkpoint with the same recipe.
Its data are the original training data plus 569 teacher-labeled rollouts on 128 tasks of the training pool. The rollouts were sampled eight per task from an earlier fine-tuned Qwen3-VL-8B at temperature 1 and judged by the three-pass teacher.
These labels adapt the student to training rollouts, and \cref{tab:main} never uses this judge.

\paragraph{Schedule and hardware.}
The learning rate follows a cosine schedule over 75 steps with four warm-up steps.
After 25 steps from the base model, we loaded the LoRA weights of this checkpoint and restarted the optimizer. We then trained 25 more steps on the reduced 362-task pool, continuing along the same cosine curve after two warm-up steps.
Prompts are limited to 8,192 tokens, and the vision encoder and projector are frozen.
Each run uses four A100 80\,GB GPUs: two serve rollouts with vLLM (one of them also serves the reward judge), and two compute the policy update.

\paragraph{Teacher audits.}
Every 25 steps, the teacher audits the four rollout groups with the highest rewards and four groups sampled at random.
Within each group, byte-identical SVGs count once and invalid outputs are excluded.
\Cref{fig:training}(b) reports reward-judge acceptance among teacher rejections. It includes only groups with differing rewards, because a group with equal rewards has zero advantage and gives no training signal.
False acceptance was 11/24 at step 25, which prompted the removal of centering and mirroring tasks, and 4/34 at step 50, the evaluated checkpoint.

\paragraph{Teacher-reward reference.}
The DAPO~\cite{dapo2025} run starts from the same base model and uses the same LoRA configuration, peak learning rate, group size, and pool of 362 tasks, with a cosine schedule over 50 steps and 5\% warm-up.
Its reward has the form of \cref{eq:reward}, with a single teacher pass in place of the reward judge.
It follows the DAPO recipe: token-level loss, asymmetric clipping with $\epsilon_{\text{low}}=0.2$ and $\epsilon_{\text{high}}=0.28$, dynamic sampling that redraws groups whose outputs all receive the same reward (at most 15 times), two policy updates per batch, and no KL term.
We evaluate its step-25 checkpoint.

\paragraph{Per-cell gains.}
\begin{table}[t]
\caption{\textbf{Paired gains over the base Qwen3.8-27B} (test split; pp). Each comparison uses the requests scored for both models; these are the point estimates of \cref{fig:training}(a).}
\label{tab:supp:training-gains}
\centering
\small
\setlength{\tabcolsep}{6pt}
\begin{tabular}{@{}l c c@{}}
\toprule
 & 4B reward & Teacher reward \\
Cell & GRPO, 50 steps & DAPO, 25 steps \\
\midrule
Text2SVG & $+5.0$ & $0.0$ \\
Image2SVG & $-0.8$ & $+3.3$ \\
Single edit & $0.0$ & $+1.7$ \\
Compound edit & $+5.8$ & $+4.2$ \\
Sequential edit & $+2.3$ & $+8.4$ \\
\midrule
All edits & $+2.7$ & $+4.7$ \\
Overall (5 cells) & $+2.5$ & $+3.5$ \\
\bottomrule
\end{tabular}
\end{table}

\Cref{tab:supp:training-gains} lists the paired gains of both runs over the base model by cell.
For the 4B-reward run, the overall paired difference on the test set is $+2.5$\,pp, with the largest point estimates on compound edits ($+5.8$\,pp) and Text2SVG ($+5.0$\,pp).
For the teacher-reward run, the largest point gain is on sequential edits ($+8.4$\,pp), the cell in which the 4B student agrees least with the teacher (\cref{tab:judge}).

\section{Judge dependence and a cross-family judge}
\label{sec:supp:limits}

The main benchmark scores use one teacher, GPT-6.1 Sol, which belongs to the same model family as two of the evaluated methods.
To measure how much the results depend on this choice, we re-judged a subset of the test requests with Claude Opus~5.5, which also drafted the tasks (\cref{sec:bench:construct}).

\paragraph{Protocol.}
We fixed 240 test requests, 48 in each of the five task cells, such that each of the 120 source designs appears twice.
The sample was drawn with a fixed seed and without regard to any outcome.
For each of the ten frontier models, the second judge received exactly the same inputs as the teacher: the same request, renderings, $L_1$ measurements, and prompt.
It judged each request once, whereas the teacher combines three passes.
If $L_0$ fails, an $L_1$ check fails a required clause, or the layout probe finds a severe defect, both judges use the deterministic rejection.
The two judges assess the same sequential outputs, using the incoming ledger of the three-pass teacher at each step.
Of the 2,400 method-request pairs, 2,387 have comparable decisions, including 248 deterministic rejections. The main evaluation excludes 12 pairs (\cref{sec:measure:accept}), and one additional pair has no valid answer from the second judge.

\begin{figure*}[t]
\centering
\includegraphics[width=\linewidth]{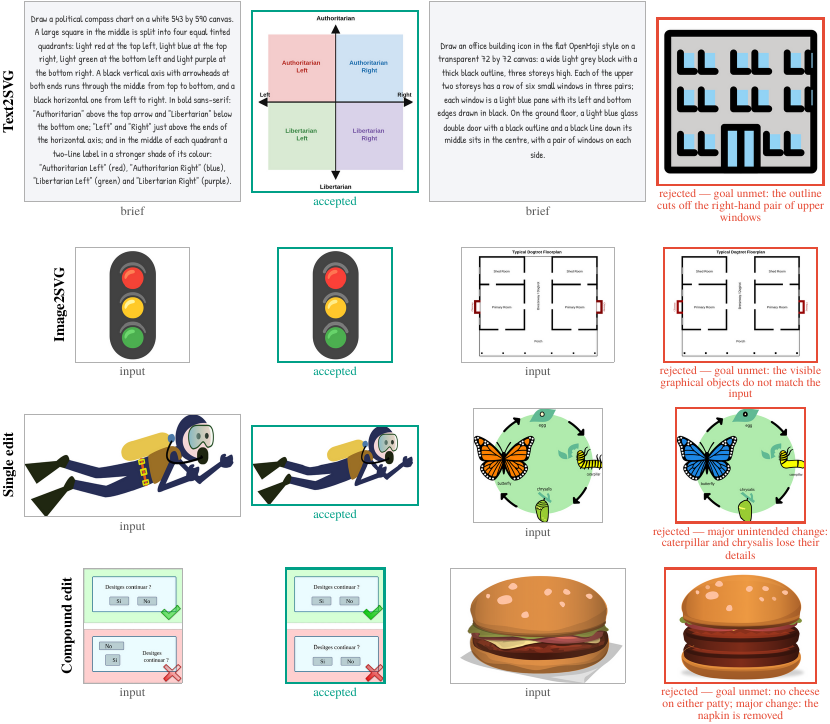}
\caption{\textbf{Accepted and rejected outputs by cell} (GPT-5.6 Sol, test split). We show the written brief for Text2SVG, the input image for Image2SVG, and a rendering of the source SVG for each edit; the edit model receives the source as SVG code. The text describes each request.}
\label{fig:supp:gallery}
\end{figure*}
\begin{figure*}[t]
\centering
\includegraphics[width=\linewidth]{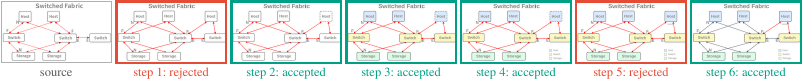}
\caption{\textbf{A sequential trajectory} (GPT-5.6 Sol, test split): the source and the output after each of the six requests described in the text.}
\label{fig:supp:gallery-seq}
\end{figure*}

\paragraph{No detectable own-family advantage.}
We contrast the teacher-minus-second-judge acceptance gap of the two GPT-5.6 methods with the same gap of the other eight methods.
The contrast is $-2.9$\,pp (95\% CI $[-7.3, +1.7]$). The negative estimate is driven mainly by GPT-5.6 Terra, for which the second judge accepts more outputs.
The corresponding contrast for the second judge and the two Claude methods is $0.0$\,pp ($[-4.5, +4.2]$).

\begin{table}[t]
\caption{\textbf{Where the two judges differ.} Decisions available under both judges, pooled over the ten methods, including 248 deterministic rejections. The last two columns count the pairs that only the second judge accepts and that only the three-pass teacher accepts.}
\label{tab:supp:crossjudge-cells}
\centering
\small
\setlength{\tabcolsep}{2.2pt}
\begin{tabular}{@{}l r cc cc@{}}
\toprule
 & & \multicolumn{2}{c}{Accepted (\%)} & \multicolumn{2}{c}{Accepted by one only} \\
\cmidrule(lr){3-4}\cmidrule(l){5-6}
Task cell & $n$ & Teacher & Second & Second & Teacher \\
\midrule
Text2SVG & 480 & 47.5 & 45.8 & 62 & 70 \\
Image2SVG & 480 & 17.9 & 38.3 & 104 & 6 \\
Single edit & 480 & 80.8 & 84.6 & 47 & 29 \\
Compound edit & 479 & 59.9 & 65.1 & 76 & 51 \\
Sequential steps & 468 & 60.9 & 68.4 & 78 & 43 \\
\midrule
All cells & 2,387 & 53.4 & 60.4 & 367 & 199 \\
\bottomrule
\end{tabular}
\end{table}

\paragraph{The second judge is more lenient.}
The second judge accepts more outputs than the teacher for all ten methods.
On Image2SVG, the teacher accepts 17.9\% and the second judge 38.3\% of the same 480 outputs (\cref{tab:supp:crossjudge-cells}).
The difference is concentrated in this cell, where the teacher more often marks the \emph{appearance} or \emph{objects} goal of a reconstruction unmet. In the other four cells, the pooled acceptance of the two judges differs by at most 7.5\,pp.
The bottom of the ranking is the same under both judges: the two Claude methods and GLM-5.3-Flash take the last three places.
Over the ten methods, the Kendall rank correlation between the two judges is $\tau_b=0.60$ (95\% source-design bootstrap CI $[0.36, 0.73]$). Between the three-pass teacher and its own first pass, it is $0.94$.

\paragraph{Agreement with human references.}
Both models were candidates in teacher selection and judged all 123 expert-labeled outputs with identical inputs (\cref{sec:supp:teacher}).
Of the 332 requirements marked unmet in the human reference, Claude Opus~5.5 marks 23 as met and GPT-6.1 Sol marks 13 as met.
This difference matters for acceptance, because a judge that marks an unmet requirement as met can pass an output that misses it.
We therefore read the comparison as follows: a more lenient judge would yield higher absolute acceptance rates, most of all for reconstruction, and methods can change rank.

\section{Example outputs}
\label{sec:supp:gallery}

The examples below show how the measurement treats individual outputs.
All come from GPT-5.6 Sol on the test split, and each carries the decision that enters \cref{tab:main}.
Within each cell and outcome, we drew candidates in random order with a fixed seed and show one whose decision is visible at this size.

\makeatletter\par\penalty-100\begingroup\dimen@=6\baselineskip\dimen@ii=\pagegoal\advance\dimen@ii-\pagetotal
\ifdim\dimen@>\dimen@ii\ifdim\dimen@ii>\z@\vfil\fi\penalty-\@M\fi\endgroup\makeatother
\paragraph{Single requests (\cref{fig:supp:gallery}).}
\begin{itemize}
\item \emph{Text2SVG.} The accepted output draws a political compass from a brief that specifies the canvas, four tinted quadrants, and two arrowed axes.
The rejected output is an office-building icon whose brief asks for six windows in three pairs on each upper storey. The outline of the building cuts off the right-hand pair, so this goal is unmet, and the teacher also reports occlusion, a severe defect.
\item \emph{Image2SVG.} Both requests ask for a static vector reconstruction of the input.
The traffic light is accepted. For the floor plan, the teacher judges unmet the goal that the visible graphical objects match the input.
\item \emph{Single edit.} ``Take off the orange weight belt with its buckles'' is accepted.
``Make the butterfly blue: every orange (\#ff8000) part of its wings becomes blue (\#1E88E5); the black and the white spots stay'' is carried out. However, the teacher reports two major unintended changes elsewhere: the caterpillar loses most of its stripes, its legs, and the appendages near its rear, and the chrysalis loses its bands and spots.
\item \emph{Compound edit.} Rearranging the badly laid-out dialog in the pink panel to match the well laid-out one is accepted.
The second request turns a hamburger into a double cheeseburger, with a second patty and cheese slice and the layers above raised. The output stacks two patties without any cheese, so this goal is unmet. The teacher also reports a major unintended change: the napkin is replaced by a blurred shadow.
\end{itemize}

\paragraph{A sequential trajectory (\cref{fig:supp:gallery-seq}).}
The task starts from a network diagram with two initial requirements: the title stays at the top, and the original boxes keep their positions and labels.
\begin{enumerate}[label=\arabic*.,leftmargin=*,itemsep=0pt]
\item Add a third Host box at the top right, linked with red double-headed arrows to the middle and far-right Switches.
\emph{Rejected:} the Host is added, but the requirement that the original boxes keep their positions and labels becomes unmet (a regression), and text overlaps.
\item Give the third Host a dashed outline to mark it as a standby machine. \emph{Accepted.}
\item Color the boxes by role: Hosts light blue, Switches light yellow, Storage light green. \emph{Accepted.}
\item Add a small legend with the three role colors in the empty bottom-right corner. \emph{Accepted.}
\item Replace the dashed outline with the word ``standby'' below the box; this retires the dashed-outline goal of step~2.
\emph{Rejected:} the goals are met, but text overlaps.
\item Make every link dark gray except the third Host's two links, which stay red. \emph{Accepted.}
\end{enumerate}
The two measures separate what each step does from the state of the whole trajectory.
Per-step acceptance charges the regression once, at step~1, and judges each later step on what it changes, so four of the six steps are accepted (\cref{sec:measure:accept}).
Trajectory acceptance requires every step to pass, so this trajectory fails at step~1 and counts as failed from that step onward in \cref{fig:sequential}(a).

\end{document}